\documentclass[10pt,twocolumn,letterpaper]{article}
\usepackage{algorithm}
\usepackage{algpseudocode}
\usepackage[pagenumbers]{cvpr} 

\usepackage{booktabs}
\usepackage{multirow}

\usepackage{xspace}

\newcommand{\method}{COMET\xspace}
\newcommand{\bench}{LIBERO-Ladder\xspace}

\newcommand{\best}[1]{\textbf{#1}}
\newcommand{\second}[1]{\underline{#1}}

\definecolor{cvprblue}{rgb}{0.21,0.49,0.74}
\definecolor{idblue}{HTML}{E3F2FD}
\definecolor{oodamber}{HTML}{FFF3E0}
\usepackage[pagebackref,breaklinks,colorlinks,allcolors=cvprblue]{hyperref}
\usepackage[capitalize,nameinlink]{cleveref}

\usepackage{color, soul}
\sethlcolor{yellow}
\soulregister{\cite}{1}
\soulregister{\ref}{1}
\soulregister{\textbf}{1}

\usepackage{xcolor}

\def\confName{CVPR}
\def\confYear{2027}

\title{Learning to Generalize across Visual Domains \\ for Vision-Language-Action Models}

\author{
Haoyu Zhang$^{1,3,4}$ \quad Yiyang Chen$^{2,3}$ \quad Yuwei Wu$^{1,4}$ \quad Mingyang Gao$^{1,4}$ \quad Guoxi Zhang$^{3}$ \\
Xilin Wang$^{3}$ \quad Zhi Gao$^{1,3,4}$ \quad Jin Chen$^{5}$ \quad Yunde Jia$^{4}$ \quad Lifeng Fan$^{3}$ \\[6pt]
\parbox{\dimexpr\textwidth-2\tabcolsep-0.6em\relax}{\centering\small
$^{1}$School of Computer Science \& Technology, Beijing Institute of Technology, Beijing, China\\
$^{2}$School of Computer Science and Technology, University of Science and Technology of China\\
$^{3}$State Key Laboratory of General Artificial Intelligence, BIGAI, Beijing, China\\
$^{4}$Guangdong Laboratory of Machine Perception and Intelligent Computing, Shenzhen MSU--BIT University, Shenzhen, China\\
$^{5}$AInnovation Co. Ltd.
}
}

\begin{document}
\maketitle


\begin{abstract}
  While Vision-Language-Action (VLA) models excel at mapping multimodal inputs to complex robotic actions within their training distributions, their success drops sharply under novel visual shifts (e.g., altered lighting or shifted camera poses), where fine-tuning requires costly target-domain data or gradient updates that hinder rapid deployment. To address this, we present \method, a \textbf{CO}ndition-aware \textbf{MET}a-learning framework that adapts VLA models to out-of-distribution visual domains. Specifically, we optimize a hypernetwork end-to-end across diverse visual domains using the action objective of the base VLA model. By encoding semantic and geometric representations, the hypernetwork directly outputs condition-specific LoRA weights. This single forward pass instantly adapts the frozen model to unseen environments, bypassing test-time fine-tuning or gradient updates. The framework remains model-agnostic, supporting VLA models with a differentiable action objective. To evaluate adaptation under various visual domains, we introduce the Ladder benchmark, a severity-graded evaluation protocol built upon LIBERO and RoboTwin, each grading several visual perturbation axes at three severity levels with compound conditions combining up to four simultaneous shifts. Extensive evaluations across simulations and real-world deployments demonstrate that \method achieves robust out-of-domain adaptation across visual perturbation axes without compromising in-domain performance. The project page is at \href{https://floy4.github.io/comet/}{here}.
\end{abstract}

\section{Introduction}

Vision-Language-Action (VLA) models~\cite{kim2024openvla,black2024pi0,pi05_2025,kim2025oft} map visual observations and language instructions directly to robot actions. They achieve remarkable performance under seen visual domains yet remain vulnerable to visual domain shifts. When deployed outside the training distribution, their performance collapses rapidly in the face of unobserved variations (e.g., lighting or viewpoint changes). Recent studies~\cite{fei2025liberoplus, guo2025robustvla, wang2025vlatest,zhang2026robotwinplus} consistently quantify this brittleness, demonstrating severe success drops across diverse visual perturbations and highlighting the critical need for robust domain adaptation.

\begin{figure}[t]
    \centering
    \includegraphics[width=\linewidth]{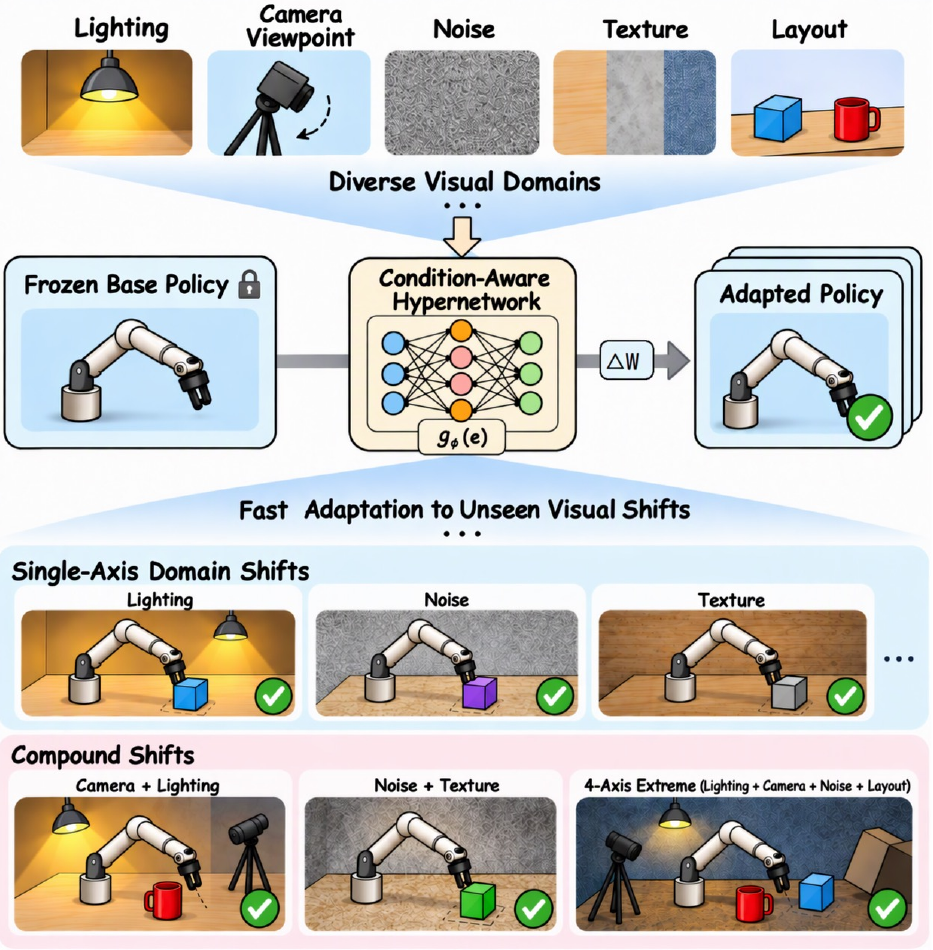}
    \vspace{-2mm}
    \caption{\method{} leverages a condition-aware hypernetwork to generate lightweight adapters (LoRA) that are integrated into a frozen base VLA model. This enables the adapted model to achieve successful task execution across both single and compound condition changes.}
    \label{fig:teaser}
\end{figure}


Several directions have been explored to improve VLA robustness against visual domain shifts, such as target-domain fine-tuning~\cite{hu2022lora}, training a unified model via domain randomization~\cite{tobin2017domain,guo2025robustvla}, and test-time adaptation~\cite{wang2021tent,liang2023survey,bai2025evolvevla,liu2026ttvla}. Despite their differences, these approaches primarily rely on optimization on target visual domains, requiring extensive training data and computational overhead. 
More importantly, their adaptation capabilities remain largely bounded by the visual conditions encountered during training, making it difficult to generalize to unseen visual domains beyond the training distribution~\cite{zhao2023pitfalls,alfarra2024constraints}. 
Beyond adaptation algorithms, existing datasets provide limited control over visual shifts and severity levels, and rarely characterize the combination between multiple simultaneous visual shifts. Consequently, they offer insufficient support for both targeted training and rigorous evaluation of VLA generalization to unseen visual conditions.

To address these issues, this paper asks two questions. (i)~Can model weights be adapted to an unseen visual domain in a single forward pass, without target-domain demonstrations, labels, or test-time gradients? (ii)~How should such adaptation be evaluated to strictly disentangle in-domain robustness from out-of-domain generalization under diverse visual shifts?

For question (i), we present \method, built on the observation that the required weight update is under a visual shift is determined by how the scene appears. \method exploits this by training a hypernetwork on a distribution of perturbed environments, supervised solely by the base model's action loss. As shown in \cref{fig:teaser}, given the visual evidence of the current scene, the hypernetwork produces the corresponding low-rank weight adaptation. We instantiate \method on different VLA backbones with different action heads and they consistently outperform their respective static fine-tuning counterparts, empirically validating the model-agnostic design. For question (ii), we introduce the Ladder benchmark, severity-graded evaluation protocols built on the LIBERO~\cite{liu2023libero} and RoboTwin 2.0~\cite{chen2025robotwin2} platforms. It not only grades perturbations at three severity levels but scales to compound conditions combining up to four simultaneous shifts, with explicit in-domain and out-of-domain splits.

On \bench benchmark, \method maintains a 98.4\% in-domain success rate while demonstrating strong out-of-distribution generalization. It achieves 91.6\% under unseen maximum severity levels, outperforming the fine-tuned $\pi_{0.5}$ baseline by 7.0 points. Furthermore, \method remains robust against unobserved compound shifts, achieving an 87.0\% average success rate compared to 81.7\% for the best joint fine-tuning model. On RoboTwin-Ladder, \method reaches 67.9\% out-of-domain success with the $\pi_{0.5}$ backbone and 49.8\% with the X-VLA backbone, suggesting that the approach transfers across simulation platforms and model architectures. These results show that generating condition-specific weights from the current observation, instead of forcing a single static weight set to cover all conditions, preserves in-domain competence while maintaining performance on unseen severity levels and compound shifts.

Our core contributions are summarized as follows:
\begin{itemize}
  \item We propose \method, a meta-learning framework that predicts domain-specific LoRA weights from visual evidence in a single forward pass, adapting any frozen VLA model without test-time gradients or target-domain demonstrations.

  \item We introduce the Ladder benchmark, a systematic extension of the LIBERO and RoboTwin 2.0 platforms. It categorizes visual perturbations into three distinct severity levels alongside complex compound conditions. To rigorously evaluate domain adaptation, the benchmark provides training and evaluation protocols with explicit in-domain and out-of-domain data splits.

  \item Experiments across four benchmarks, three VLA backbones, and real-world deployment validate the effectiveness of the meta-learning framework. \method preserves in-domain performance and outperforms baselines on unseen severity levels and compound visual shifts.
\end{itemize}


\section{Related Work}
\label{sec:related}

\paragraph{Foundation models for manipulation.}
Foundation models for manipulation fall into two families. Vision-Language-Action (VLA) models such as OpenVLA~\cite{kim2024openvla} and the $\pi$ family~\cite{black2024pi0,pi05_2025} fine-tune vision-language backbones for robot control, and subsequent variants improve efficiency and objectives, including OpenVLA-OFT~\cite{kim2025oft}, SmolVLA~\cite{shukor2025smolvla}, and the world-model-based VLA-JEPA~\cite{sun2026vlajepa}. World action models (WAMs)~\cite{bi2025motus,kim2026cosmos,li2026lingbotva,yuan2026fastwam} instead generate actions through a video world model. Despite strong results on benchmarks such as LIBERO~\cite{liu2023libero}, these models degrade sharply under visual domain shifts. On the evaluation side, VLATest~\cite{wang2025vlatest} and LIBERO-Plus~\cite{fei2025liberoplus} quantify this fragility largely under single-axis perturbations, and LIBERO-CTRL~\cite{sawada2026beyond} pairs single-axis conditions with one simultaneous condition for diagnosis. Our \bench{} extends the evaluation by enforcing strict out-of-distribution evaluation splits across extreme compound severities. Training-time mitigation injects perturbations into the training distribution, where domain randomization~\cite{tobin2017domain} samples perturbations broadly in simulation and RobustVLA~\cite{guo2025robustvla} enforces action consistency under adversarial ones. Both distill robustness into a single static model that cannot adapt after deployment.

\paragraph{Meta-learning and hypernetworks.}
Meta-learning offers two approaches to fast adaptation. Gradient-based methods~\cite{finn2017maml,raghu2020anil} learn initializations that a few gradient steps adapt, whereas hypernetworks~\cite{ha2016hypernetworks} learn to output the adapted weights directly in a single forward pass. Recent work applies this idea to LoRA adapter generation~\cite{sharma2024hyperlora,liu2026shine}. HDT~\cite{xu2023hdt} initializes adapters for decision transformers. Hyper-LoRA~\cite{sharma2024hyperlora} and WIZARD~\cite{bianchi2026wizard} generate LoRA weights for robot policies from demonstration videos or task instructions, and SHINE~\cite{liu2026shine} performs single-pass LoRA generation for language models. These methods condition the generated weights on task instructions or on target-domain demonstrations. \method{} instead conditions generation on the visual domain, encoding the scene with frozen DINOv3~\cite{simeoni2025dinov3} features and camera extrinsics and training the hypernetwork end-to-end through the base model's action loss.

\paragraph{Test-time adaptation.}
Test-time adaptation updates the model online during deployment. Existing methods for adapting policies to new environments often incur deployment overhead. TENT~\cite{wang2021tent} initiated online adaptation by entropy minimization, and follow-up work attributes severe error accumulation and source forgetting to such updates~\cite{wang2022cotta}. Recent studies adapt online from environment feedback~\cite{bai2025evolvevla} or test-time reinforcement learning~\cite{liu2026ttvla}. Other adaptation approaches operate by modulating internal activations via conditioning (FiLM~\cite{perez2018film}) or adapting the input context directly (Retrieval-VLA~\cite{zhang2026retrievalvla}). Even one-shot adaptation methods like DART~\cite{kang2026dart} still demand one target-domain demonstration and a separate fine-tuning process for each condition. In contrast, \method{} requires neither test-time optimization nor target-domain demonstrations, since the hypernetwork outputs the domain-specific LoRA weights in a single forward pass from the observation.

\section{Method}
\label{sec:method}

\subsection{Problem formulation and overview}
\label{sec:method:overview}

Let $\pi_\theta(a \mid o, \ell)$ denote a base Vision-Language-Action (VLA) model parameterized by $\theta$, which maps visual observations $o$ and language instructions $\ell$ to action chunks $a$, with training loss $\mathcal{L}_{\text{action}}(\theta; o, \ell, a)$. A visual domain $D$ denotes a perturbed visual condition of the environment, such as shifted lighting or a moved camera. We write $(o, \ell, a) \sim D$ for demonstration episodes collected under $D$. The domain changes only the visual observations, while the tasks and instructions of the environment stay the same. Fine-tuning on a target domain $D$ computes
\begin{equation}
\theta_D^{\mathrm{FT}} = \arg\min_{\theta}\, \mathbb{E}_{(o, \ell, a) \sim D}\, [\mathcal{L}_{\text{action}}(\theta; o, \ell, a)],
\label{eq:action_loss}
\end{equation}
which requires both target-domain demonstrations and iterative optimization.

We formulate visual domain adaptation as a meta-learning problem. By training across multiple tasks within a domain, we adapt the frozen model to each domain. We learn a hypernetwork $g_\phi$ that maps per-frame visual evidence to weight updates, where the domain-level delta $\Delta\theta_D$ averages the per-frame predictions of frames sampled under $D$ (\cref{sec:method:training}). The adapted model operates with the combined weights:
\begin{equation}
    \theta_D = \theta + \Delta\theta_D.
\label{eq:formulation_weights}
\end{equation}
The base parameters $\theta$ remain permanently frozen. The meta-learning objective optimizes $\phi$ across the training domains to minimize the same action loss:
\begin{equation}
    \min_{\phi}\, \mathbb{E}_{D}\, \mathbb{E}_{(o, \ell, a) \sim D} \big[ \mathcal{L}_{\text{action}}(\theta + \Delta\theta_D;\, o, \ell, a) \big].
\label{eq:formulation_objective}
\end{equation}

Optimizing \cref{eq:formulation_objective} can be regarded as a bi-level optimization process. The \emph{outer loop} optimizes $\phi$ across the training domains. The \emph{inner loop}, which performs the fast adaptation of the model to each domain, is not solved by iterative optimization. Instead, it is replaced by a direct prediction from $g_\phi$. 

\begin{figure}[t]
    \centering
    \includegraphics[width=\linewidth]{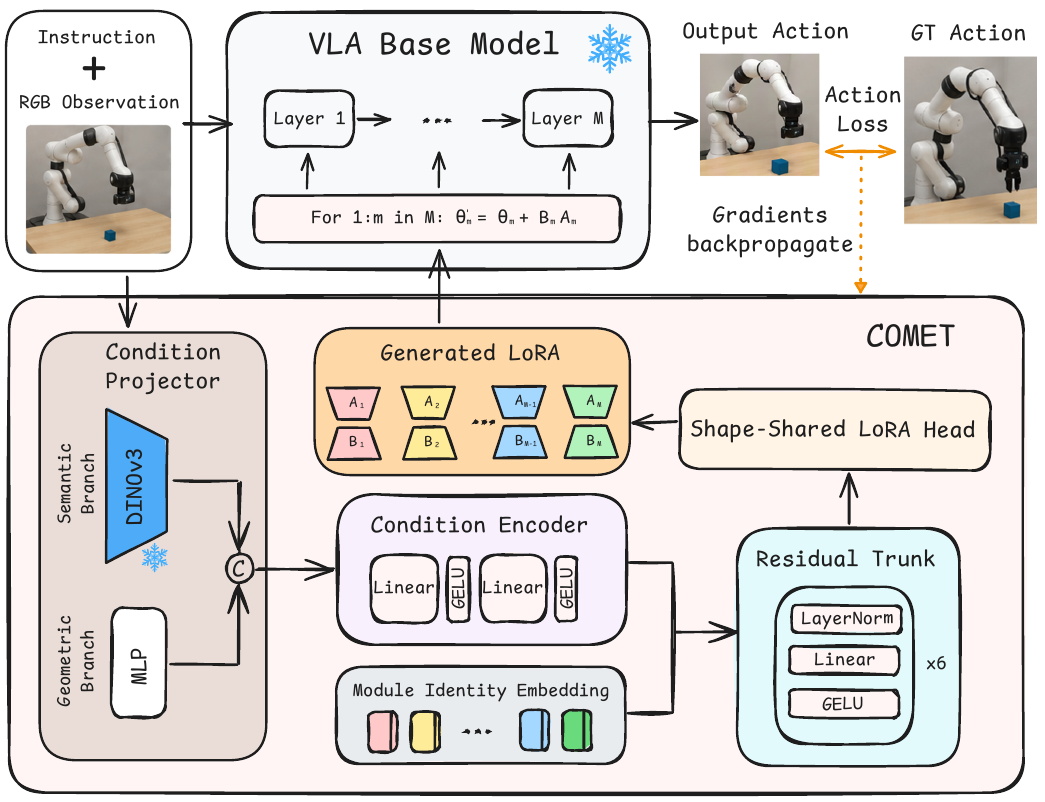}
    \vspace{-2mm}
    \caption{Framework of \method{}. The hypernetwork $g_\phi$ processes the visual evidence $e$ via a Condition Projector and a Condition Encoder, and a residual trunk guided by module identity embeddings decodes LoRA factors $\{A_m, B_m\}$ through a shape-shared LoRA Head. The factors update the frozen VLA model $\pi_\theta$, with $g_\phi$ trained end-to-end by the action loss.}
    \label{fig:method}
\end{figure}

As shown in \cref{fig:method}, during training, the hypernetwork processes the visual evidence of each training domain and produces weight updates that are evaluated on episodes from that domain through the action loss. During testing, the same hypernetwork processes evidence from the current scene and produces the adapter in one forward pass.

\subsection{Hypernetwork training}
\label{sec:method:training}

We instantiate $g_\phi$ as a LoRA generator. The visual evidence of the base camera is constructed from a semantic branch and a geometric branch. The frozen DINOv3~\cite{simeoni2025dinov3} semantic branch encodes a single frame by its patch-token mean $\bar{z}$, and the geometric branch encodes the relative camera extrinsics $p$ through an MLP. The two branches are concatenated into a per-frame evidence
\begin{equation}
e = \big[\bar{z}; \text{MLP}(p)\big].
\label{eq:evidence}
\end{equation}

\begin{algorithm}[t]
\caption{\method{} training and testing.}
\label{alg:method}
\begin{algorithmic}[1]
\Require Training domains $\{D\}$ with episodes $(o, \ell, a) \sim D$, frozen model $\pi_\theta$, hypernetwork $g_\phi$, LoRA rank $r$, frame count $k$
\Ensure Trained $g_\phi$
\For{each training step}
  \State Sample a domain $D$ and episodes $(o, \ell, a) \sim D$
  \State Sample $k$ frames from episodes of $D$ and compute per-frame evidence $e$ from \cref{eq:evidence}
  \State Compute the average of the per-frame predictions $\{A_m, B_m\}_{m=1}^{M} \leftarrow \frac{1}{k}\sum_{j=1}^{k} g_\phi(e_j)$ by \cref{eq:hypernet}
  \State Apply the factors to the frozen backbone by \cref{eq:inject} to obtain $\theta_D$
  \State Update $\phi$ by $\nabla_{\phi}\, \mathcal{L}_{\text{action}}(\theta_D; o, \ell, a)$, with $\theta$ frozen (\cref{eq:formulation_objective})
\EndFor
\State \textbf{Testing:} for an unseen domain $D^{*}$, feed the current frame and extrinsics of each episode and output $\theta_{D^{*}} = \theta + \Delta\theta_{D^{*}}$ in a single forward pass (\cref{eq:test_adapt})
\end{algorithmic}
\end{algorithm}

Given visual evidence $e$, the hypernetwork generates a pair of rank-$r$ LoRA factors $A_m \in \mathbb{R}^{r \times d^{\mathrm{in}}_m}$ and $B_m \in \mathbb{R}^{d^{\mathrm{out}}_m \times r}$ for each of the $M$ target linear layers in the frozen backbone. Internally, a condition projector first maps $e$ into a latent space, and a condition encoder (sequential Linear-GELU blocks) refines the representation. A six-block residual trunk, which takes as side input a module identity embedding $u_m$ for each target module ($m = 1, \dots, M$), processes this representation into per-module features. A shape-shared LoRA head then decodes these features into the final factors:
\begin{equation}
\{A_m, B_m\}_{m=1}^{M} = g_\phi(e).
\label{eq:hypernet}
\end{equation}
Modules with identical weight dimensions share a single linear decoder.
Each pair of factors is applied to its corresponding module as a low-rank weight update:
\begin{equation}
\theta_m' = \theta_m + B_m A_m, \qquad m = 1, \dots, M.
\label{eq:inject}
\end{equation}
Collectively, these $M$ updates realize the weight delta $\Delta\theta_D$ in \cref{eq:formulation_weights}. During training, the hypernetwork predicts one factor set for each sampled frame, and these predictions are averaged into a single adapter before injection. This low-rank parametrization makes the prediction tractable, as $g_\phi$ regresses a compact family of weight updates rather than full model weights. 
\cref{alg:method} summarizes the complete training and testing procedure.

Supervision flows only through the action loss. We instantiate \method on different base models with both flow-matching and L1 regression losses, suggesting that VLA models with a differentiable action objective can serve as the backbone.

\subsection{Testing}
\label{sec:method:routing}

At deployment, the model receives an observation and an instruction $\ell^{*}$ from an unseen domain $D^{*}$. At the start of each episode, the current frame and extrinsics are mapped to LoRA factors in a single forward pass, and the adapter remains fixed during execution. The adapted weights are
\begin{equation}
\theta_{D^{*}} = \theta + \Delta\theta_{D^{*}},
\label{eq:test_adapt}
\end{equation}
where $e^{*}$ is the evidence of the current frame in $D^{*}$, and $\Delta\theta_{D^{*}}$ is formed by applying \cref{eq:inject} to the factors $g_\phi(e^{*})$. Training averages the per-frame predictions only to estimate the domain-level delta, so a single prediction from the current frame serves directly as the test-time adapter. After this pass, $\pi_{\theta_{D^{*}}}$ executes $\ell^{*}$ with the generated weights. The hypernetwork forward pass takes 17--26 ms across the three backbones. More implementation details and latency are discussed in the supplementary material.


\section{The Ladder benchmark}
\label{sec:benchmark}
\begin{figure}[t]
\centering
\includegraphics[width=\linewidth]{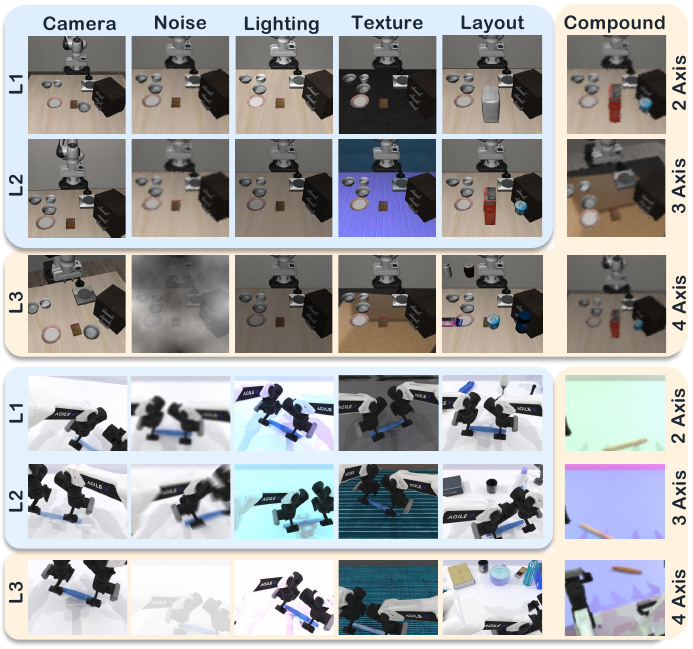}
\caption{\textbf{Visualization of the Ladder benchmark conditions.} \textbf{Top:} \bench{} with five single-axis perturbations at three ordered severity levels. \textbf{Bottom:} RoboTwin-Ladder over dual-arm tasks. \textbf{Right:} Compound conditions with two to four axes at their $L3$ severity. \textcolor{idblue}{\rule{1em}{0.8em}} shading denotes $L1$ and $L2$ (in-domain). \textcolor{oodamber}{\rule{1em}{0.8em}} shading denotes $L3$ and compound (out-of-domain).}
\label{fig:benchmark}
\end{figure}

We introduce the \emph{Ladder benchmark}, a pair of severity-graded evaluation protocols and their accompanying training datasets. It comprises \bench{} on the LIBERO simulation platform~\cite{liu2023libero} and RoboTwin-Ladder on RoboTwin 2.0~\cite{chen2025robotwin2}, adapting the perturbation settings of RoboTwin-Plus~\cite{zhang2026robotwinplus}. \bench{} covers five visual perturbation axes---camera, lighting, noise, texture, and layout---with severity graded by axis-specific statistics, and RoboTwin-Ladder covers the five visual counterparts plus robot initial states, with severity set directly by generation parameters. Example renders are shown in \cref{fig:benchmark}, and the grading rules are given in the supplementary material.


\begin{table*}[t]
\centering
\caption{\bench{} single-axis results (success rate \%). Best per column in \textbf{bold}, second best \underline{underlined}.}
\label{tab:main}
\footnotesize
\setlength{\tabcolsep}{2.0pt}
\begin{tabular*}{\textwidth}{@{\extracolsep{\fill}} l | ccc ccc ccc ccc ccc | cc}
\toprule
& \multicolumn{3}{c|}{Camera} & \multicolumn{3}{c|}{Lighting} & \multicolumn{3}{c|}{Noise} & \multicolumn{3}{c|}{Texture} & \multicolumn{3}{c|}{Layout} & \multirow{2}{*}{ID Avg} & \multirow{2}{*}{OOD Avg} \\
\cmidrule(lr){2-4} \cmidrule(lr){5-7} \cmidrule(lr){8-10} \cmidrule(lr){11-13} \cmidrule(lr){14-16}
& $L1$ & $L2$ & $L3$ & $L1$ & $L2$ & $L3$ & $L1$ & $L2$ & $L3$ & $L1$ & $L2$ & $L3$ & $L1$ & $L2$ & $L3$ & & \\
\midrule
\multicolumn{18}{l}{\emph{Zero-shot}} \\
\midrule
SmolVLA~\cite{shukor2025smolvla} & 14.0 & 10.5 & 8.3 & 35.0 & 23.0 & 36.0 & 14.0 & 9.0 & 7.8 & 68.0 & 32.0 & 64.0 & 17.0 & 22.5 & 2.0 & 24.5 & 23.6 \\
VLA-JEPA~\cite{sun2026vlajepa} & \second{86.0} & \second{90.5} & 63.3 & \best{100.0} & 93.0 & 84.0 & 96.5 & 67.0 & 71.0 & \second{99.0} & \second{97.0} & 95.5 & \second{96.0} & 89.5 & \second{68.0} & 91.5 & 76.4 \\
Fast-WAM~\cite{yuan2026fastwam} & 60.0 & 50.5 & 21.8 & 93.0 & \second{96.0} & \best{95.0} & 96.5 & 77.0 & 58.0 & 78.0 & 76.0 & 21.0 & 92.0 & 88.5 & 63.0 & 80.8 & 51.8 \\
Cosmos-Policy~\cite{kim2026cosmos} & 84.8 & 71.8 & \second{81.8} & \second{99.0} & \second{96.0} & \second{92.0} & 94.0 & 96.0 & 94.0 & 83.0 & 91.0 & 85.5 & \second{96.0} & 92.0 & 67.0 & 90.4 & 84.1 \\
\midrule
\multicolumn{18}{l}{\emph{One-shot}} \\
\midrule
DART~\cite{kang2026dart} & 78.5 & 77.0 & 66.3 & 70.0 & 58.0 & 56.0 & 66.8 & 59.0 & 55.0 & 80.0 & 74.0 & 70.0 & \second{96.0} & \second{93.5} & 64.0 & 75.3 & 62.3 \\
\midrule
\multicolumn{18}{l}{\emph{Fine-tuned}} \\
\midrule
OpenVLA-OFT$^{\dagger}$~\cite{kim2025oft} & 57.5 & 64.8 & 54.8 & 75.0 & 69.0 & 66.0 & 67.0 & 66.0 & 65.0 & 70.0 & 68.0 & 61.0 & 69.0 & 60.5 & 46.0 & 66.7 & 58.6 \\
$\pi_{0.5}^{\dagger}$~\cite{pi05_2025} & 83.0 & 81.0 & 70.8 & 98.0 & 95.0 & \best{95.0} & \second{96.8} & \second{97.0} & \second{97.0} & \second{99.0} & \second{97.0} & \second{97.3} & 93.0 & 93.0 & 63.0 & \second{93.3} & \second{84.6} \\
\method{} (OFT) & 62.5 & 75.3 & 56.5 & 84.0 & 76.0 & 82.0 & 80.0 & 76.0 & 79.0 & 78.0 & 76.0 & 75.8 & 72.0 & 69.5 & 47.0 & 74.9\,{\scriptsize(+8.2)} & 68.1\,{\scriptsize(+9.5)} \\
\method{} (\ensuremath{\pi_{0.5}}) & \best{95.3} & \best{95.3} & \best{95.0} & \best{100.0} & \best{98.0} & \second{92.0} & \best{100.0} & \best{99.0} & \best{99.0} & \best{100.0} & \best{100.0} & \best{97.8} & \best{97.0} & \best{99.0} & \best{74.0} & \best{98.4}\,{\scriptsize(+5.1)} & \best{91.6}\,{\scriptsize(+7.0)} \\
\bottomrule
\end{tabular*}
\end{table*}

\begin{table}[t]
\centering
\caption{\bench{} compound conditions results (success rate \%). Best per column in \textbf{bold}, second best \underline{underlined}.}
\label{tab:compound}
\footnotesize
\setlength{\tabcolsep}{3pt}
\begin{tabular*}{\columnwidth}{@{\extracolsep{\fill}} lcccc}
\toprule
Method & 2-Axis & 3-Axis & 4-Axis & Avg \\
\midrule
SmolVLA~\cite{shukor2025smolvla} & 9.0 & 20.0 & 3.0 & 10.7 \\
VLA-JEPA~\cite{sun2026vlajepa} & 65.3 & 58.5 & 54.0 & 59.3 \\
Fast-WAM~\cite{yuan2026fastwam} & 59.5 & 42.0 & 32.0 & 44.5 \\
Cosmos-Policy~\cite{kim2026cosmos} & \best{87.5} & 81.3 & \second{82.0} & \second{83.6} \\
DART~\cite{kang2026dart} & 26.0 & 24.0 & 25.0 & 25.0 \\
OpenVLA-OFT$^{\dagger}$~\cite{kim2025oft} & 58.5 & 59.0 & 54.0 & 57.2 \\
$\pi_{0.5}^{\dagger}$~\cite{pi05_2025} & \second{85.5} & \second{81.5} & 78.0 & 81.7 \\
\method{} (OFT) & 80.3 & 74.3 & 57.0 & 70.5\,{\scriptsize(+13.3)} \\
\method{} (\ensuremath{\pi_{0.5}}) & \second{85.5} & \best{85.5} & \best{90.0} & \best{87.0}\,{\scriptsize(+5.3)} \\
\bottomrule
\end{tabular*}
\end{table}

Each axis has three severity levels, $L1$, $L2$, and $L3$, ordered by the grading statistic of the axis, where $L1$ and $L2$ are in-domain and covered by the training dataset and $L3$ lies beyond the training distribution. Cross-method averages show that this ordering produces monotonically decreasing performance on nearly all axes (see the supplementary material). Compound conditions include two to four distinct axes at their $L3$ severity, and are out-of-domain by construction, since the training dataset contains only single-axis perturbations.

\textbf{Dataset construction.} We build our dataset from physically perturbed \emph{demonstrations} rather than visually augmented image renders, so every episode is a successful trajectory. Each episode carries a condition label computed with the same grading statistic as the benchmark, and the labels are never required at test time. Such per-condition labeled datasets are not yet available in the community, and we will release ours to facilitate future research.

For camera shifts, we re-render the original demonstrations from perturbed viewpoints. For the remaining axes, we re-execute the actions of the clean demonstrations in perturbed environments, injecting action noise to diversify trajectories, and keep only successful ones, which also adds episodes for severity levels with few demonstrations. We apply this construction to every task of each platform rather than a subset, obtaining approximately 11k episodes for \bench{} and 12k for RoboTwin-Ladder, with each single-axis condition serving as one training domain.

\textbf{Evaluation.} \bench{} comprises 15 single-axis conditions plus compound conditions, evaluated on every task of the four standard LIBERO task suites with 10 trials per task, where the $L3$ layout level, for example, injects 8--10 distractor objects against a training maximum of 7. RoboTwin-Ladder evaluates 50 tasks under the official RoboTwin-Plus protocol, also with 10 trials per task, and its texture axis is sampled identically at all severity levels.

\section{Experiments}
\label{sec:exp}

\subsection{Setup}
\label{sec:exp:setup}

\textbf{Training implementation.} We train \method{} ($\pi_{0.5}$), \method{} (OFT), and two static LoRA baselines, $\pi_{0.5}^{\dagger}$ and OpenVLA-OFT$^{\dagger}$, on the \bench{} training dataset of \cref{sec:benchmark}. On RoboTwin-Ladder, we train \method{} ($\pi_{0.5}$), \method{} (X-VLA), and models with $^{\dagger}$, where $^{\dagger}$ denotes fine-tuning on the RoboTwin-Ladder dataset. \method{} and all $^{\dagger}$ baselines, including the full-parameter ones, train for 30,000 steps on eight 48-GB GPUs, and the training details of all models are given in the supplementary material.

\begin{table*}[t]
\begin{minipage}[t]{0.56\textwidth}
\centering
\caption{LIBERO-Plus (success rate \%).  $^*$ denotes our reproduced results. Best per column in \textbf{bold}, second best \underline{underlined}.}
\label{tab:plus}
\footnotesize
\setlength{\tabcolsep}{2pt}
\begin{tabular*}{\linewidth}{@{\extracolsep{\fill}} lcccccc}
\toprule
Method & Camera & Lighting & Noise & Texture & Layout & Avg \\
\midrule
OpenVLA~\cite{kim2024openvla} & 0.8 & 8.1 & 15.2 & 34.8 & 28.5 & 17.5 \\
NORA~\cite{hung2025nora} & 2.2 & 45.7 & 12.8 & 58.6 & 62.1 & 36.3 \\
UniVLA~\cite{bu2025univla} & 1.8 & 69.0 & 21.2 & 81.0 & 31.9 & 41.0 \\
$\pi_0$~\cite{black2024pi0} & 13.8 & 85.0 & 79.0 & 81.4 & 68.9 & 65.6 \\
$\pi_0$-FAST~\cite{pertsch2025fast} & 65.1 & 73.2 & 74.4 & 73.2 & 68.8 & 70.9 \\
RIPT-VLA~\cite{tan2025riptvla} & 55.2 & 88.4 & 73.5 & 91.6 & 74.2 & 76.6 \\
OpenVLA-OFT~\cite{kim2025oft} & 56.4 & 88.7 & 75.8 & 93.3 & 74.2 & 77.7 \\
$\pi_{0.5}^*$~\cite{pi05_2025} & 75.4 & \best{94.4} & 87.0 & \second{94.6} & \second{77.3} & 85.7 \\
OpenVLA-OFT$_m$+PT$^*$~\cite{fei2025liberoplus} & \best{92.0} & 93.5 & \second{87.4} & 93.1 & 69.2 & \second{87.0} \\
\method{} (\ensuremath{\pi_{0.5}}) & \second{79.6} & \second{93.6} & \best{89.9} & \best{96.0} & \best{77.8} & \best{87.4} \\
\bottomrule
\end{tabular*}
\end{minipage}\hfill
\begin{minipage}[t]{0.41\textwidth}
\centering
\caption{LIBERO (success rate \%). Best per column in \textbf{bold}, second best \underline{underlined}.}
\label{tab:libero}
\footnotesize
\setlength{\tabcolsep}{2pt}
\begin{tabular*}{\linewidth}{@{\extracolsep{\fill}} lccccc}
\toprule
Method & Spatial & Object & Goal & Long & Avg \\
\midrule
DP~\cite{chi2023diffusion} & 78.3 & 92.5 & 68.3 & 50.5 & 72.4 \\
Octo~\cite{octo2024} & 78.9 & 85.7 & 84.6 & 51.1 & 75.1 \\
OpenVLA~\cite{kim2024openvla} & 84.7 & 88.4 & 79.2 & 53.7 & 76.5 \\
$\pi_0$-FAST~\cite{pertsch2025fast} & 96.4 & 96.8 & 88.6 & 60.2 & 85.5 \\
$\pi_0$~\cite{black2024pi0} & 96.8 & 98.8 & 95.8 & 85.2 & 94.2 \\
$\pi_{0.5}$~\cite{pi05_2025} & \second{98.8} & 98.2 & \best{98.0} & 92.4 & 96.9 \\
OpenVLA-OFT~\cite{kim2025oft} & 97.6 & 98.4 & \second{97.9} & 94.5 & 97.1 \\
VLA-JEPA~\cite{sun2026vlajepa} & 96.2 & \second{99.6} & 97.2 & \second{95.8} & 97.2 \\
Fast-WAM~\cite{yuan2026fastwam} & 98.2 & \best{100.0} & 97.0 & 95.2 & \second{97.6} \\
\method{} (\ensuremath{\pi_{0.5}}) & \best{99.0} & \second{99.6} & 96.8 & \best{98.0} & \best{98.4} \\
\bottomrule
\end{tabular*}
\end{minipage}
\end{table*}

\textbf{Baselines.} We compare against three groups of baselines, following the row groups of \cref{tab:main}. \emph{Zero-shot} baselines are four public checkpoints spanning two model families, VLA models (VLA-JEPA~\cite{sun2026vlajepa} and SmolVLA~\cite{shukor2025smolvla}) and world action models (Fast-WAM~\cite{yuan2026fastwam} and Cosmos-Policy~\cite{kim2026cosmos}). On RoboTwin-Ladder we further evaluate three public checkpoints trained with domain randomization (DR), namely LingBot-VA~\cite{li2026lingbotva}, MOTUS~\cite{bi2025motus}, and Fast-WAM~\cite{yuan2026fastwam}. The \emph{one-shot} baseline is DART~\cite{kang2026dart}, which adapts to each test condition from a single demonstration via weight arithmetic, following the official recipe (see the supplementary material). The \emph{fine-tuned} baselines ($^{\dagger}$) are $\pi_{0.5}^{\dagger}$~\cite{pi05_2025}, OpenVLA-OFT$^{\dagger}$~\cite{kim2025oft}, Fast-WAM$^{\dagger}$~\cite{yuan2026fastwam}, LiLa-WAM$^{\dagger}$~\cite{yang2026lilawam}, and X-VLA$^{\dagger}$~\cite{zheng2025xvla}, trained on our severity-graded dataset. Together with \method, these baselines cover public models evaluated without adaptation, one-shot adaptation, and a single static model fine-tuned on the in-domain perturbed data, while our approach generates domain-specific weights in a single forward pass. The relative camera extrinsics are obtained directly from the simulation or through calibration in the real world.

\textbf{Benchmarks.} We evaluate in simulation on \bench{}, LIBERO-Plus, LIBERO under the standard protocol, and RoboTwin-Ladder. Real-world experiments are discussed in \cref{sec:exp:real}. 

\subsection{Simulation experiments}
\label{sec:exp:sim}

\textbf{\bench.} \cref{tab:main} reports the 15 single-axis conditions; \cref{tab:compound} reports the compound conditions. \method{} (\ensuremath{\pi_{0.5}}) attains the best in-domain (ID) average (98.4\%) and the best out-of-domain (OOD) average (91.6\%). We highlight three core findings:

(1) \textbf{Generalization to unseen severity levels.} At the unobserved $L3$ severity, \method{} (\ensuremath{\pi_{0.5}}) maintains $>90\%$ success on the camera, lighting, noise, and texture axes. Notably, it achieves the best layout score (74.0\%) despite distractor densities exceeding the training distribution, outperforming the strongest zero-shot baseline (VLA-JEPA, 68.0\%). The layout gap reflects the nature of the perturbation — layout changes alter spatial structure rather than visual appearance, so DINOv3 features can identify the domain shift but provide less precise guidance for the spatial adjustment the adapter must make. In contrast, all zero-shot baselines and one-shot DART drop below 70\% on at least one $L3$ condition and four of five axes, respectively.

(2) \textbf{Robustness to compound domain shifts.} Moving beyond single-axis perturbations illustrated by \cref{tab:compound}, \method{} (\ensuremath{\pi_{0.5}}) establishes robust performance under compound visual shifts, achieving the highest overall average (87.0\%) and maintaining 90.0\% success on the most complex four-axis combinations. Notably, baseline performance degrades severely as the number of simultaneous perturbations increases: Fast-WAM drops from 59.5\% on two-axis conditions to 32.0\% on four-axis combinations, and DART averages only 25.0\% overall. In contrast, \method{} (\ensuremath{\pi_{0.5}}) remains stable across these configurations. This suggests the hypernetwork generalizes to unseen combinations of visual shifts during inference.

(3) \textbf{Meta-learned generation surpasses static LoRA fine-tuning.} Trained on in-domain data, the $\pi_{0.5}^{\dagger}$ baseline uses a single LoRA to model all perturbations. While this approach reaches 93.3\% in-domain, it degrades to 84.6\% at $L3$ (e.g., dropping to 70.8\% on extreme camera shifts). In contrast, \method{} (\ensuremath{\pi_{0.5}}) sustains 91.6\% out-of-domain. By employing a hypernetwork to map visual evidence to targeted adapter weights, our framework avoids the representational compromise of forcing a single set of weights to accommodate diverse domain shifts. Consequently, this condition-aware generation outperforms the static LoRA baseline by 7.0 points in average OOD success rate. 

\textbf{LIBERO-Plus.} While \bench{} evaluates specific severity levels across multiple trials to compute a stable success rate, LIBERO-Plus employs a single-trial protocol over a broader, differently calibrated mixture of severities. \cref{tab:plus} shows that \method{} (\ensuremath{\pi_{0.5}}) achieves the best overall average of 87.4\%. \method{} (\ensuremath{\pi_{0.5}}) outperforms other baselines. Even against OpenVLA-OFT$_m$+PT, which was post-trained on 20k trajectories from this perturbed dataset, \method{} (\ensuremath{\pi_{0.5}}) demonstrates better performance, despite not observing data from this distribution during training.

\begin{table*}[t]
\centering
\caption{RoboTwin-Ladder single-axis results (success rate \%). Best per column in \textbf{bold}, second best \underline{underlined}.}
\label{tab:robotwin}
\footnotesize
\setlength{\tabcolsep}{1.0pt}
\begin{tabular*}{\textwidth}{@{\extracolsep{\fill}} l | c ccc ccc ccc ccc ccc ccc | cc}
\toprule
& \multirow{2}{*}{Clean} & \multicolumn{3}{c|}{Camera} & \multicolumn{3}{c|}{Lighting} & \multicolumn{3}{c|}{Noise} & \multicolumn{3}{c|}{Texture} & \multicolumn{3}{c|}{Robot} & \multicolumn{3}{c|}{Layout} & \multicolumn{2}{c}{Avg} \\
\cmidrule(lr){3-5} \cmidrule(lr){6-8} \cmidrule(lr){9-11} \cmidrule(lr){12-14} \cmidrule(lr){15-17} \cmidrule(lr){18-20} \cmidrule(lr){21-22}
& & $L1$ & $L2$ & $L3$ & $L1$ & $L2$ & $L3$ & $L1$ & $L2$ & $L3$ & $L1$ & $L2$ & $L3$ & $L1$ & $L2$ & $L3$ & $L1$ & $L2$ & $L3$ & ID & OOD \\
\midrule
X-VLA$^{\dagger}$~\cite{zheng2025xvla} & 65.6 & 42.4 & 14.0 & 6.4 & 66.0 & 64.4 & 61.6 & 52.0 & 45.2 & 38.4 & 59.2 & 58.8 & 58.4 & 70.4 & \second{69.6} & 64.6 & 40.4 & 34.8 & 30.0 & 51.4 & 43.2 \\
Fast-WAM$^{\dagger}$~\cite{yuan2026fastwam} & 50.4 & 47.2 & 47.6 & 38.8 & 56.4 & 56.4 & 55.2 & 58.4 & 55.2 & 47.6 & 54.4 & 54.8 & 59.2 & 44.8 & 44.4 & 44.4 & 50.8 & 50.0 & 49.6 & 51.7 & 49.1 \\
LiLa-WAM$^{\dagger}$~\cite{yang2026lilawam} & 59.6 & 54.8 & 50.4 & 34.0 & 62.4 & 51.6 & 49.6 & 65.2 & 55.2 & \second{58.8} & 58.0 & 56.4 & 56.0 & 56.8 & 56.0 & 49.6 & 55.2 & 49.6 & \second{57.6} & 56.0 & 50.9 \\
$\pi_{0.5}^{\dagger}$~\cite{pi05_2025} & \second{70.4} & \second{67.2} & \second{56.4} & \second{46.8} & 63.6 & 55.6 & 54.4 & \second{66.8} & \second{58.8} & 56.0 & 61.2 & 60.4 & 61.6 & 61.6 & 50.0 & 47.2 & \second{63.2} & \second{59.6} & 56.4 & \second{60.4} & \second{53.7} \\
\method{} (X-VLA) & 67.2 & 46.8 & 19.6 & 17.6 & \second{70.0} & \second{65.6} & \second{63.6} & 61.6 & 48.0 & 49.2 & \second{67.2} & \second{69.0} & \second{66.8} & \second{72.0} & \best{72.2} & \best{70.6} & 50.0 & 38.4 & 31.2 & 56.7\,{\scriptsize(+5.3)} & 49.8\,{\scriptsize(+6.6)} \\
\method{} ($\pi_{0.5}$) & \best{72.8} & \best{76.8} & \best{68.4} & \best{62.4} & \best{71.2} & \best{74.4} & \best{71.8} & \best{73.6} & \best{72.4} & \best{65.6} & \best{71.2} & \best{69.8} & \best{71.6} & \best{75.6} & 68.8 & \second{69.6} & \best{70.2} & \best{65.8} & \best{66.4} & \best{71.5}\,{\scriptsize(+11.1)} & \best{67.9}\,{\scriptsize(+14.2)} \\
\bottomrule
\end{tabular*}
\end{table*}

\begin{table}[t]
\centering
\caption{RoboTwin-Ladder compound conditions results (success rate \%). Best per column in \textbf{bold}, second best \underline{underlined}.}
\label{tab:robotwin:compound}
\footnotesize
\setlength{\tabcolsep}{3pt}
\begin{tabular*}{\columnwidth}{@{\extracolsep{\fill}} lcccc}
\toprule
Method & 2-Axis & 3-Axis & 4-Axis & Avg \\
\midrule
LingBot-VA (DR)~\cite{li2026lingbotva} & 28.4 & 25.6 & 12.0 & 22.0 \\
MOTUS (DR)~\cite{bi2025motus} & 51.0 & 27.6 & 18.8 & 32.5 \\
Fast-WAM (DR)~\cite{yuan2026fastwam} & \best{58.0} & \second{35.8} & \second{20.8} & \second{38.2} \\
\midrule
X-VLA$^{\dagger}$~\cite{zheng2025xvla} & 19.6 & 17.8 & 8.0 & 15.1 \\
Fast-WAM$^{\dagger}$~\cite{yuan2026fastwam} & 29.2 & 15.4 & 13.6 & 19.4 \\
$\pi_{0.5}^{\dagger}$~\cite{pi05_2025} & 30.8 & 26.4 & 14.4 & 23.9 \\
LiLa-WAM$^{\dagger}$~\cite{yang2026lilawam} & 47.2 & 27.2 & 20.0 & 31.5 \\
\method{} (X-VLA) & 24.0 & 26.0 & 18.0 & 22.7\,{\scriptsize(+7.6)} \\
\method{} ($\pi_{0.5}$) & \second{52.4} & \best{39.6} & \best{32.4} & \best{41.5}\,{\scriptsize(+17.6)} \\
\bottomrule
\end{tabular*}
\end{table}

Error analysis reveals performance bottlenecks at specific perturbation extremes. The most prominent deficit occurs on the camera axis, which yields 79.6\%. We attribute this gap to the uncalibrated nature of the LIBERO-Plus camera pool, which contains severe perspective distortions. Such extreme shifts likely push the observation features beyond the range of conditions covered by training, degrading the quality of generated adapter weights.

\textbf{LIBERO.} To verify that our adaptation mechanism does not compromise manipulation skills, we evaluate under the standard LIBERO protocol. As shown in \cref{tab:libero}, our method achieves a 98.4\% average, exceeding strong baselines including Fast-WAM (+0.8), VLA-JEPA (+1.2), and the $\pi_{0.5}$ base checkpoint (+1.5). These results demonstrate that our training preserves nominal clean-scene competence.

\textbf{RoboTwin-Ladder.} \method{} ($\pi_{0.5}$) achieves the best ID average of 71.5\% and the best OOD average of 67.9\%, leading all baselines (\cref{tab:robotwin}). \method{} (X-VLA) attains 56.7\% in-domain and 49.8\% out-of-domain, improving over the X-VLA${}^{\dagger}$ baseline by 5.3 and 6.6 points respectively. The performance gap stems from X-VLA's reduced modulation capacity, driven by its lower LoRA rank, fewer target modules, and a weaker baseline. Under compound conditions (\cref{tab:robotwin:compound}), \method{} ($\pi_{0.5}$) again leads with the best overall average of 41.5\%, followed by Fast-WAM (DR) (38.2\%). The DR baselines are strong on compound conditions because their post-training already samples random perturbation combinations at scale, on the order of 25k randomized episodes. \method{} reaches comparable compound performance from approximately 12k severity-graded episodes.

\subsection{Real-world experiments}
\label{sec:exp:real}

\begin{figure*}[t]
\centering
\includegraphics[width=\linewidth]{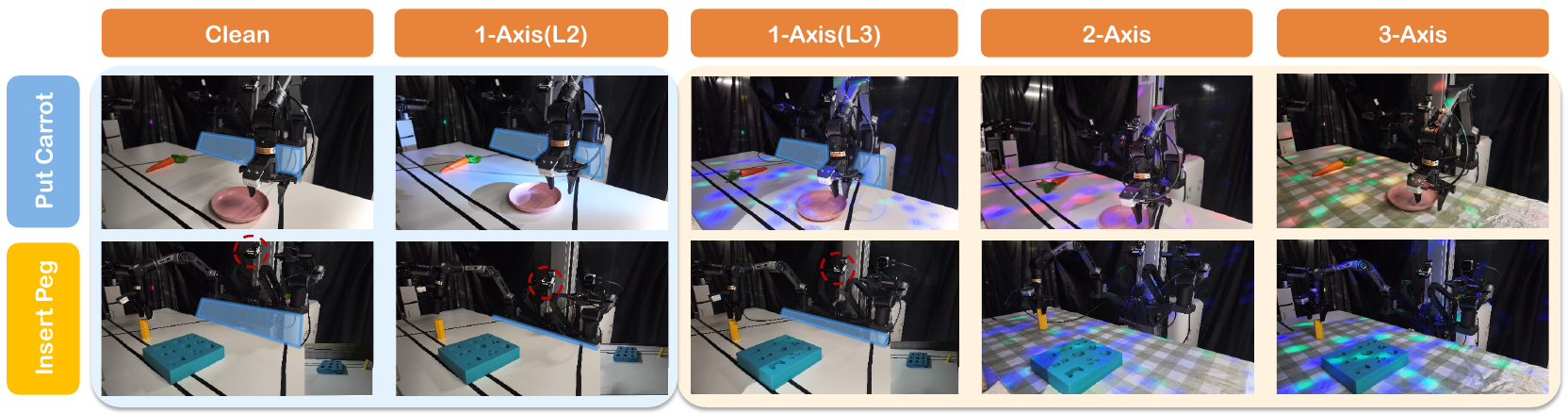}
\caption{The real-world experiments are conducted under diverse lighting, camera viewpoints, and backgrounds. Red dashed circles and blue shaded areas highlight different viewpoints, with the corresponding main-view images shown at the bottom right. \textcolor{idblue}{\rule{1em}{0.8em}} shading denotes in-domain. \textcolor{oodamber}{\rule{1em}{0.8em}} shading denotes out-of-domain. Additional visualizations are provided in the supplementary material.}
\label{fig:real}
\end{figure*}

\paragraph{Setup and Tasks.}
We deploy our framework on the AgileX COBOT Magic platform with two Piper arms. As shown in \cref{fig:real}, we evaluate two bimanual tabletop tasks, Carrot on Plate and Peg Insertion, under three visual domains of lighting, camera pose, and the tabletop background. The full hardware and dataset setup is given in the supplementary material.

\paragraph{Training and Evaluation.}
We compare \method{} directly against $\pi_{0.5}^{\dagger}$~\cite{pi05_2025}. To explicitly test generalization, we train both models on a mixed dataset of the base scene and the three single-factor scenes. After 30k training steps, we evaluate the frozen models under the in-domain conditions seen during training (clean scenes and $L2$ conditions), and under unobserved conditions covering the $L3$ severity and compound shifts. Results are shown in \cref{tab:real}.

\begin{table}[htbp]
\centering
\caption{Real-robot results. The ID column includes clean scenes and $L2$ conditions. Best per column in \textbf{bold}.}
\label{tab:real}
\scriptsize
\setlength{\tabcolsep}{1pt}
\begin{tabular*}{\columnwidth}{@{\extracolsep{\fill}} l cccc cccc}
\toprule
Task & \multicolumn{4}{c}{Carrot on Plate} & \multicolumn{4}{c}{Peg Insertion} \\
\cmidrule(lr){2-5} \cmidrule(lr){6-9}
Method & ID & $L3$ & 2-Axis & 3-Axis & ID & $L3$ & 2-Axis & 3-Axis \\
\midrule
$\pi_{0.5}^{\dagger}$ & 19/20 & 26/30 & 24/30 & 7/10 & 10/20 & 5/30 & 2/30 & 0/10 \\
\method{} (\ensuremath{\pi_{0.5}}) & \textbf{20/20} & \textbf{29/30} & \textbf{27/30} & \textbf{9/10} & \textbf{13/20} & \textbf{7/30} & \textbf{6/30} & \textbf{3/10} \\
\bottomrule
\end{tabular*}
\vspace{-10pt}
\end{table}

\paragraph{Results.}
The in-domain conditions in \cref{tab:real} are covered by the training data, and the remaining conditions are unobserved during training. \method{} outperforms the $\pi_{0.5}^{\dagger}$ baseline on every condition of both tasks. On Carrot on Plate it reaches 100\% in-domain and remains at least 90\% under all out-of-domain conditions, while the baseline degrades from 95\% to 70\%. Peg Insertion is harder for both models. The baseline falls from 50\% in-domain to 16.7\% at $L3$ and to 0\% under three-axis shifts, while \method{} obtains 65\%, 23.3\%, and 30\%. These gains on unobserved conditions demonstrate that \method{} performs well in real-world deployment.

\subsection{Ablation studies}
\label{sec:exp:ablation}

\begin{table}[t]
\centering
\caption{Ablations on condition fusion mechanism and evidence representation (success rate \%). Evaluated on \bench. Best per column in \textbf{bold}.}
\label{tab:ablation}
\footnotesize
\setlength{\tabcolsep}{2pt}
\begin{tabular*}{\columnwidth}{@{\extracolsep{\fill}} lccccccc}
\toprule
Variant & $L1$ & $L2$ & $L3$ & 2-Axis & 3-Axis & 4-Axis & Avg \\
\midrule
\method{} (\ensuremath{\pi_{0.5}}) & \best{98.5} & \best{98.3} & \best{91.6} & \best{85.5} & \best{85.5} & \best{90.0} & \best{91.6} \\
\midrule
\multicolumn{8}{l}{\emph{Condition fusion}} \\
\midrule
FiLM fusion & 98.2 & 97.6 & 84.2 & 76.3 & 75.0 & 79.3 & 85.1 \\
FiLM + dropout & 93.5 & 92.7 & 90.2 & 80.3 & 80.0 & 84.3 & 86.8 \\
\midrule
\multicolumn{8}{l}{\emph{Evidence source}} \\
\midrule
$\pi_{0.5}$ visual prefix & 91.1 & 89.7 & 89.6 & 78.3 & 77.5 & 82.0 & 84.7 \\
\bottomrule
\end{tabular*}
\vspace{-5pt}
\end{table}

\textbf{Condition fusion mechanism.} \method{} directly concatenates the semantic and geometric embeddings. We compare this against FiLM~\cite{perez2018film}, which utilizes the geometric embedding to generate scale-and-shift modulations for the semantic features. As indicated by \cref{tab:ablation}, while FiLM achieves comparable in-domain performance, it experiences severe out-of-domain degradation: dropping to 84.2\% at $L3$ ($-7.4$ points) and below 80\% under all compound shifts. This suggests that affine modulation overfits to in-domain visual distributions, whereas direct concatenation better preserves the structural integrity of semantic evidence during extreme severity shifts. Furthermore, randomly dropping the condition input during training alleviates this OOD degradation but reduces the ID performance of FiLM.

\textbf{Evidence representation.} As shown in \cref{tab:ablation}, replacing the semantic and geometric branches with the frozen VLA model's visual-prefix features degrades in-domain success to 90.4\% ($-8.0$ points) and the overall average to 84.7\% ($-6.9$ points). The base model's visual embeddings are optimized only for action prediction, limiting their sensitivity to broader domain variations. In contrast, a foundation vision encoder like DINOv3 provides a more robust representation of the scene, allowing the hypernetwork to identify the visual domain even under extreme perturbations.

\begin{table}[t]
\centering
\caption{Ablations on adapter module coverage (success rate \%). Best per column in \textbf{bold}. Evaluated on \bench.}
\label{tab:ablation:modules}
\footnotesize
\setlength{\tabcolsep}{2pt}
\begin{tabular*}{\columnwidth}{@{\extracolsep{\fill}} lccccccc}
\toprule
Modules & $L1$ & $L2$ & $L3$ & 2-Axis & 3-Axis & 4-Axis & Avg \\
\midrule
458 (all) & \best{98.5} & \best{98.3} & \best{91.6} & \best{85.5} & \best{85.5} & \best{90.0} & \best{91.6} \\
226 (top 50\%) & 96.3 & 94.8 & 89.7 & 80.0 & 78.5 & 76.3 & 85.9 \\
113 (top 25\%) & 91.6 & 89.4 & 81.5 & 71.3 & 69.0 & 65.8 & 78.1 \\
\bottomrule
\end{tabular*}
\vspace{-5pt}
\end{table}

\textbf{Adapter module coverage.} We rank all 458 target modules by a sensitivity score and prune adapter coverage by this ranking. \cref{tab:ablation:modules} shows that restricting coverage to the top 226 sensitive modules yields a moderate $L3$ drop, while further reducing it to 113 drops the average from 91.6\% to 78.1\%. A small subset of modules thus preserves most in-domain performance, while robust out-of-domain generalization relies on modulating a broader set of layers. More ranking analysis is given in the supplementary material.

\section{Conclusion}
\label{sec:conclusion}

We presented \method, a meta-learning framework that addresses visual domain shift by mapping the semantic and geometric evidence of the current scene directly to condition-specific LoRA weights. A hypernetwork, trained end-to-end through the frozen model's action loss, generates these weights in a single forward pass, so VLA models with a differentiable action objective can serve as the backbone and adaptation requires no test-time fine-tuning or target-domain demonstrations. To evaluate such adaptation, we introduced the Ladder benchmark built on LIBERO and RoboTwin, which separates in-domain conditions from unseen severity levels and compound shifts. Extensive evaluations suggest that \method achieves robust out-of-domain adaptation across visual perturbations without sacrificing in-domain performance.

Current limitations include reliance on explicit camera extrinsics and additional parameter overhead. Future work will address these by extracting geometric information from visual observations and compressing the hypernetwork.

\section*{LLM Usage Statement}
We used large language models (ChatGPT and Claude) exclusively for language polishing and coding assistance. All ideas, framework designs, and experiments were conducted by the authors.
{\small
\bibliographystyle{ieeenat_fullname}
\bibliography{main}
}

\clearpage
\appendix
\section{Severity-level definitions for \bench}
\label{suppl:severity}

Each perturbation axis of \bench{} is graded by an axis-specific statistic, measured on the perturbed image or read from the applied perturbation parameters (\cref{tab:levels}). The camera axis uses fixed score cuts. Lighting, noise, and layout are graded by sorting the instances of each task by the statistic and splitting them into three equal groups, and texture is graded by clustering. Identical statistics and rules are used to organize the training dataset and to construct the benchmark evaluation.

\begin{table}[h]
\centering
\caption{Severity grading for \bench.}
\label{tab:levels}
\footnotesize
\setlength{\tabcolsep}{3pt}
\begin{tabular*}{\columnwidth}{@{\extracolsep{\fill}}llp{1.95cm}}
\toprule
Axis & Statistic & Grading \\
\midrule
Camera & $\mathrm{rot}^{\circ} + 0.5\,t_{\mathrm{cm}}$ & fixed cuts at 15 and 35 \\
Lighting & $\bar{L} + 0.5\,\bar{w}$ & three equal groups by rank \\
Noise & $-\log_{10}\mathrm{var}(\lVert\nabla L\rVert)$ & three equal groups by rank \\
Texture & $[\sin\bar{h}, \cos\bar{h}, \bar{v}]$ & clustering, sorted dark to bright \\
Layout & object count & three equal groups by rank \\
\bottomrule
\end{tabular*}
\end{table}


\textbf{Camera.} The score is the applied rotation angle plus $0.5\times$ translation in cm, read directly from the known extrinsics of the re-rendered demonstrations. The identity setting and the smallest perturbation are merged into $L1$, with cuts at 15 and 35.

\textbf{Lighting.} Perturbations modify the diffuse and specular attributes of the MuJoCo lights. The score combines mean luma and color warmth, with $L = 0.299R + 0.587G + 0.114B$ and $w = \bar{R} - \bar{B}$ both over the full frame. The darkest group serves as $L3$ and the brightest as $L1$. 

\textbf{Noise.} The score is $-\log_{10}$ of the variance of the luma-gradient magnitude, computed with central differences over the full frame. The clean actions are re-executed in the simulator, while one of five visual corruption operators is applied to the resulting observations. Motion blur applies directional kernels at a random angle within $\pm45^{\circ}$, Gaussian blur maps the severity level to an increasing filter $\sigma$, zoom blur stacks several magnification rates, fog blends procedural fractal noise additively, and glass blur combines Gaussian blur with per-pixel displacement over several iterations.

\textbf{Texture.} Perturbations replace the scene textures with a family of 4K texture assets. Features are the circular hue encoding $[\sin\bar{h}, \cos\bar{h}, \bar{v}]$ over a tabletop patch (H 60--90\%, W 20--80\% of the frame). The instances are clustered into three groups by $k$-means (seed 0, 50 iterations). The three groups are then sorted from darkest to brightest and assigned to $L1$--$L3$. $L3$ textures are held out from training and therefore constitute an out-of-domain evaluation split.

\textbf{Layout.} Layout changes edit the MuJoCo scene definitions at the BDDL text level. Each object on the table receives a yaw-rotation and placement sampling interval, and distractors are inserted from the asset library. The object count of each instance is obtained with Qwen3.5-9B served by vLLM, prompted to count the distinct physical objects on the tabletop---including task objects and distractors.


\section{RoboTwin-Ladder perturbation parameters}
\label{suppl:robotwin-params}

Severity levels are set directly by generation parameters, adapted from RoboTwin-Plus~\cite{zhang2026robotwinplus}. \cref{tab:levels:robotwin} lists the per-level parameters of the six axes.

\begin{table}[h]
\centering
\caption{RoboTwin-Ladder generation parameters per severity level.}
\label{tab:levels:robotwin}
\footnotesize
\setlength{\tabcolsep}{3pt}
\begin{tabular*}{\columnwidth}{@{\extracolsep{\fill}}p{1.9cm}p{2.1cm}p{1.3cm}p{1.5cm}}
\toprule
Axis & $L1$ & $L2$ & $L3$ \\
\midrule
Camera (distance scale) & 0.95--1.00, rot 0--2$^{\circ}$ & 0.84--0.875 & 0.76--0.83 \\
Lighting (filter intensity) & default & [3.0, 3.28] & [3.32, 3.5] \\
Sensor noise & motion blur, Gaussian & zoom & fog, glass \\
Robot (joint $\sigma$, clip) & 0.06, 0.225 & 0.10, 0.225 & 0.15, 0.15 \\
Layout (distractors) & 3--6 & 7--10 & 11--15 \\
Texture & \multicolumn{3}{p{4.9cm}}{distinct texture sets within the same parameter range} \\
\bottomrule
\end{tabular*}
\end{table}

Camera shifts are applied with probability 1.0. The camera distance is scaled toward the scene center. At $L1$ the lighting keeps the default setting. Specular effects and shadow or directional effects are each added with 50\% probability. Parameters within each noise type are randomized by the simulator. The joint perturbation randomizes the initial joint pose of both arms once per episode, drawing each joint offset from $\mathcal{N}(0, \sigma)$ around the home pose and clipping it, with the grippers excluded from this path. The clip is an absolute worst-case bound and does not scale with $\sigma$. 25\% of episodes place the grippers at extreme positions, and a target-pose perturbation (position std 0.02\,m, rotation $\le 15^{\circ}$) applies to the layout axis at all levels, while the task instructions remain unchanged. The texture axis uses distinct texture sets across levels while sampling color tint, metallicity, and roughness continuously from the same parameter ranges. The $L3$ texture set is held out from training and therefore constitutes an OOD split, although the three levels have no severity ordering. Compound conditions sample $k \in \{2, 3, 4\}$ axes per episode using their designated $L3$ evaluation settings, leaving the remaining axes unperturbed.

\section{Severity grading validity}
\label{suppl:severity-validity}

This section evaluates whether the severity grading protocol produces conditions of increasing difficulty, by computing the cross-method average success rate at each severity level for the Ladder benchmark, following the severity-grading tradition of ImageNet-C~\cite{hendrycks2019robustness}.

\subsection{Cross-method averages}

\cref{tab:severity-validity:libero} reports the mean success rate across all nine methods evaluated on \bench{} at each axis and severity level. \cref{tab:severity-validity:robotwin} reports the same for the six methods on RoboTwin-Ladder.

\begin{table}[h]
\centering
\caption{\bench{} cross-method mean success rates (\%).}
\label{tab:severity-validity:libero}
\footnotesize
\begin{tabular*}{\columnwidth}{@{\extracolsep{\fill}}lcccc}
\toprule
Axis & $L1$ & $L2$ & $L3$ & $\Delta(L1{-}L3)$ \\
\midrule
Camera  & 69.1 & 68.5 & 57.6 & $+11.5$ \\
Lighting & 83.8 & 78.2 & 77.6 & $+6.2$ \\
Noise    & 79.1 & 71.8 & 69.5 & $+9.6$ \\
Texture  & 83.9 & 79.0 & 74.2 & $+9.7$ \\
Layout   & 80.9 & 78.7 & 54.9 & $+26.0$ \\
\midrule
Global   & 79.3 & 75.2 & 66.8 & $+12.5$ \\
\bottomrule
\end{tabular*}
\end{table}

\begin{table}[h]
\centering
\caption{RoboTwin-Ladder cross-method mean success rates (\%).}
\label{tab:severity-validity:robotwin}
\footnotesize
\begin{tabular*}{\columnwidth}{@{\extracolsep{\fill}}lcccc}
\toprule
Axis & $L1$ & $L2$ & $L3$ & $\Delta(L1{-}L3)$ \\
\midrule
Camera  & 55.9 & 42.7 & 34.3 & $+21.6$ \\
Lighting & 64.9 & 61.3 & 59.4 & $+5.5$ \\
Noise    & 62.9 & 55.8 & 52.6 & $+10.3$ \\
Texture  & 61.9 & 61.5 & 62.3 & $-0.4$ \\
Robot    & 63.5 & 60.2 & 57.7 & $+5.8$ \\
Layout  & 55.0 & 49.7 & 48.5 & $+6.5$ \\
\midrule
Global   & 60.7 & 55.2 & 52.5 & $+8.2$ \\
\bottomrule
\end{tabular*}
\end{table}

\subsection{Findings}

\textbf{The grading protocol produces meaningful severity ordering.}
On \bench{}, all five axes show monotonically decreasing cross-method averages ($L1 > L2 > L3$), and the global average decreases from 79.3\% to 66.8\%. On RoboTwin-Ladder, all five severity-graded axes are monotonic, while texture is an ungraded OOD axis without severity ordering. The global average decreases from 60.7\% to 52.5\%. These results suggest that the grading statistics produce conditions of increasing difficulty on all severity-graded axes.

\textbf{Layout shows the largest severity gap.}
On \bench{}, the layout axis produces the steepest drop ($-26.0$ points from $L1$ to $L3$). The drop reflects the qualitative shift in task complexity once the distractor count exceeds the range seen in training, which remains challenging even for the strongest zero-shot baselines.

\textbf{Lighting shows the smallest inter-level gap.}
The $\Delta(L2{-}L3)$ of the lighting axis on \bench{} is only $+0.6$ points. Most of the lighting drop therefore happens between $L1$ and $L2$, and both $L1$ and $L2$ average higher than $L3$, preserving the overall monotonic ordering.

\begin{table*}[t]
\centering
\caption{Fine-tuning configurations of the $^{\dagger}$ baselines. All models train for 30,000 steps on $8\times$A40 GPUs. LiLa-WAM$^{\dagger}$, X-VLA$^{\dagger}$, and Fast-WAM$^{\dagger}$ are trained on RoboTwin-Ladder, OpenVLA-OFT$^{\dagger}$ on \bench, and $\pi_{0.5}^{\dagger}$ on both datasets.}
\label{tab:impl:baselines}
\footnotesize
\setlength{\tabcolsep}{4pt}
\begin{tabular}{@{}lp{3.4cm}p{2.7cm}p{1.1cm}p{0.9cm}p{3.8cm}@{}}
\toprule
Model & Backbone & Fine-tuning & Batch size (per GPU) & Grad. accum. & Optimizer \\
\midrule
LiLa-WAM$^{\dagger}$ & 0.5B with frozen DINOv3~\cite{simeoni2025dinov3} ViT-L/16, 0.2B trainable & full parameters & 16 & 2 & AdamW, cosine from $2\mathrm{e}{-4}$ to $5\mathrm{e}{-5}$ \\
X-VLA$^{\dagger}$ & 0.9B, Florence2 with a 24-layer DiT flow-matching head & full parameters and soft prompts & 8 & 1 & AdamW with lr $1\mathrm{e}{-4}$ \\
Fast-WAM$^{\dagger}$ & 6.73B mixture-of-transformers for joint video and action diffusion & full parameters & 2 & 4 & AdamW with ZeRO-1, optimizer states sharded over ranks \\
$\pi_{0.5}^{\dagger}$ & PaliGemma VLM with an action expert & LoRA, rank 16 & 8 & 1 & AdamW, cosine from $2\mathrm{e}{-4}$ to $2\mathrm{e}{-5}$, warmup 500, clip 1.0, weight decay 0.01 \\
OpenVLA-OFT$^{\dagger}$ & Llama-2 based VLA & LoRA, rank 16 & 8 & 1 & AdamW, cosine from $6\mathrm{e}{-4}$ to $6\mathrm{e}{-5}$, warmup 500, clip 1.0, weight decay 0.01 \\
\bottomrule
\end{tabular}
\end{table*}

\textbf{Texture on RoboTwin-Ladder has no severity ordering.}
The $L3$ texture set is disjoint from the $L1$ and $L2$ texture sets used for training and therefore constitutes an out-of-domain split. However, all three levels use the same ranges for color tint, metallicity, and roughness, so they are not ordered by perturbation severity. The cross-method averages (61.9, 61.5, and 62.3) are consequently similar across levels. Excluding this ungraded axis from the OOD average does not change the conclusion, shifting the out-of-domain gain of \method{} (X-VLA) from $+6.6$ to $+6.2$ points and that of \method{} ($\pi_{0.5}$) from $+14.2$ to $+15.0$ points.

\textbf{Individual methods may show per-axis non-monotonicity.}
While the cross-method averages are monotonically decreasing on all graded axes, individual methods occasionally score higher at $L3$ than at $L1$ or $L2$ on a specific axis. On \bench{}, such inversions exceed three points in 6 of 45 method-axis pairs, typically among methods that already score close to the maximum (e.g., Cosmos-Policy scoring 84.8/71.8/81.8 on camera) or close to the minimum (e.g., SmolVLA). Such inversions can arise from finite-trial variation and model-specific sensitivities that are not fully captured by axis-level metrics.

\section{Dataset statistics and evaluation protocol}
\label{suppl:dataset}

\cref{tab:dataset:libero} and \cref{tab:dataset:robotwin} report the collected episodes per axis and severity level for both benchmarks. Training uses only the in-domain levels. \bench{} covers ten single-axis domains plus the clean domain, with 11,771 training episodes, while RoboTwin-Ladder covers twelve single-axis domains plus the clean domain, with 12,397 training episodes. $L3$ episodes are reserved for evaluation and never used for training.

\begin{table}[h]
\centering
\caption{\bench{} episodes per axis and severity level. $L3$ is used for evaluation only.}
\label{tab:dataset:libero}
\footnotesize
\begin{tabular*}{\columnwidth}{@{\extracolsep{\fill}}lrrr}
\toprule
Axis & $L1$ & $L2$ & $L3$ \\
\midrule
Camera & 779 & 810 & 968 \\
Lighting & 1,201 & 1,159 & 996 \\
Noise & 993 & 1,260 & 1,103 \\
Texture & 1,762 & 1,052 & 559 \\
Layout & 315 & 747 & 676 \\
Clean & 1,693 & -- & -- \\
\bottomrule
\end{tabular*}
\end{table}

\begin{table}[h]
\centering
\caption{RoboTwin-Ladder episodes per axis and severity level. $L3$ is used for evaluation only.}
\label{tab:dataset:robotwin}
\footnotesize
\begin{tabular*}{\columnwidth}{@{\extracolsep{\fill}}lrrr}
\toprule
Axis & $L1$ & $L2$ & $L3$ \\
\midrule
Camera & 887 & 819 & 794 \\
Lighting & 621 & 831 & 1,048 \\
Noise & 1,000 & 500 & 1,000 \\
Texture & 722 & 997 & 781 \\
Robot & 885 & 1,056 & 559 \\
Layout & 830 & 749 & 875 \\
Clean & 2,500 & -- & -- \\
\bottomrule
\end{tabular*}
\end{table}

Evaluation follows the official protocol of each platform with 10 trials per task, giving 400 trials per method and condition on \bench{} (40 tasks) and 500 on RoboTwin-Ladder. Compound conditions are sampled per evaluation episode with $k \in \{2, 3, 4\}$ axes using their designated $L3$ evaluation settings on both benchmarks, and each compound group is evaluated with the same 10-trials-per-task protocol. \bench{} uses the four LIBERO task suites. Spatial tests novel spatial layouts while keeping task and object types fixed, Object introduces novel objects under the same tasks and layouts, Goal introduces new tasks with the same objects and layouts, and Long contains longer-horizon tasks with a broader variety of objects and layouts. RoboTwin-Ladder evaluates the 50 dual-arm manipulation tasks of RoboTwin 2.0.

\section{Implementation details}
\label{suppl:impl}

\begin{table}[h]
\centering
\caption{Training configurations of \method{} on the three backbones. All models train for 30,000 steps on $8\times$A40 GPUs with a batch size of 8 per GPU, using AdamW with weight decay 0.01, a linear warmup of 500 steps, and cosine decay to 10\% from a peak learning rate of $1.5\mathrm{e}{-4}$.}
\label{tab:impl:ours}
\footnotesize
\setlength{\tabcolsep}{3pt}
\begin{tabular*}{\columnwidth}{@{\extracolsep{\fill}}lccc}
\toprule
Backbone & LoRA rank & Batch size & Learning rate \\
\midrule
OpenVLA-OFT & 16 & 8 & $1.5\mathrm{e}{-4}$ \\
$\pi_{0.5}$ & 16 & 8 & $1.5\mathrm{e}{-4}$ \\
X-VLA & 8 & 8 & $1.5\mathrm{e}{-4}$ \\
\bottomrule
\end{tabular*}
\end{table}

\textbf{Training details.} The configurations of all fine-tuned methods are included in \cref{tab:impl:baselines}. \cref{tab:impl:ours} lists the training configuration of \method{} on the three backbones. The $^{\dagger}$ baselines Fast-WAM~\cite{yuan2026fastwam}, LiLa-WAM~\cite{yang2026lilawam}, X-VLA~\cite{zheng2025xvla}, and $\pi_{0.5}^{\dagger}$ are fine-tuned on our RoboTwin-Ladder dataset from their officially released codebases ($\pi_{0.5}^{\dagger}$ additionally on \bench). The DR checkpoints are publicly released and evaluated without further training. The clean-scene scores of the fine-tuned WAM baselines are lower than originally reported because fine-tuning uses our severity-graded dataset (12{,}397 episodes), a much smaller corpus than the data used to train the original checkpoints.

\begin{table}[h]
\centering
\caption{DART reproduction configuration.}
\label{tab:impl:dart}
\footnotesize
\begin{tabular*}{\columnwidth}{@{\extracolsep{\fill}}lp{5.6cm}}
\toprule
Item & Setting \\
\midrule
Backbone & $\pi_{0.5}$, action horizon 50, discrete-state prompt \\
Cameras & one base camera and two wrist cameras \\
Fine-tuning & full parameters, 1{,}000 steps per domain \\
Optimizer & AdamW, batch 64, lr $5\mathrm{e}{-5}$ constant, clip 1.0 \\
Arithmetic & SVD, 99.75\% energy cut, SAR gating, greedy selection \\
Scaling & $\delta = \alpha\,\mathrm{SAR}\,(\tau_{\mathrm{tgt}} - P\tau_{\mathrm{src}})$, $\alpha = 0.8$ \\
\bottomrule
\end{tabular*}
\end{table}

\textbf{DART reproduction.} We reproduce DART following its official recipe. The base checkpoint is $\pi_{0.5}$ with an action horizon of 50 and the discrete-state prompt convention, and each condition provides one demonstration in the clean scene and one in the perturbed scene. Both are fine-tuned from the base checkpoint with full parameters (1{,}000 steps each, AdamW, batch size 64, constant learning rate $5\mathrm{e}{-5}$, gradient clipping 1.0), and the domains are processed serially with a merge after each fine-tuning. The weight arithmetic operates on every parameter leaf of $\pi_{0.5}$. The task vectors $\tau_{\mathrm{src}} = w_{\mathrm{src}} - w_{\mathrm{base}}$ and $\tau_{\mathrm{tgt}} = w_{\mathrm{tgt}} - w_{\mathrm{base}}$ are decomposed by SVD, and the target subspace is truncated at 99.75\% cumulative singular energy. The subspace-alignment ratio (SAR) measures the fraction of $\tau_{\mathrm{src}}$ inside this subspace, and greedy column selection identifies the source directions shared with the target subspace. The merged update is $\delta = \alpha \cdot \mathrm{SAR} \cdot (\tau_{\mathrm{tgt}} - P_{\mathrm{common}}\,\tau_{\mathrm{src}})$ with $\alpha = 0.8$. One-dimensional leaves (normalization vectors) use the degenerate rule $\delta = \alpha\,(\tau_{\mathrm{tgt}} - \tau_{\mathrm{src}})$. \cref{tab:impl:dart} summarizes the configuration.

\textbf{Target modules.} The hypernetwork generates LoRA factors for the linear layers of each frozen backbone, and the target modules follow each backbone's official structure. \cref{tab:impl:oft}, \cref{tab:impl:pi05}, and \cref{tab:impl:xvla} list the target modules and their counts for the three backbones. For each backbone, \method{} and its fine-tuned baseline use the same target modules, following the corresponding official fine-tuning recipe.

\textbf{Hypernetwork architecture.} The conditioning input concatenates the 1024-dimensional DINOv3 features with the 7-dimensional camera extrinsics, giving a 1031-dimensional condition. A single MLP with GELU activations maps it to a 512-dimensional condition feature (1031 to 256, then 256 to 512). Each target module carries a learned 256-dimensional identity embedding, and the trunk consists of six residual blocks, each taking the concatenation of the condition feature and the module embedding as a 768-dimensional input. An output projection then maps the trunk output to a 512-dimensional per-module feature through layer normalization, a linear layer, and a GELU activation. The decoders form groups by weight shape, and each group has separate heads for the two factors, mapping the 512-dimensional feature to $A\in\mathbb{R}^{r\times d^{\mathrm{in}}}$ and $B\in\mathbb{R}^{d^{\mathrm{out}}\times r}$.

\begin{table}[h]
\centering
\caption{LoRA target modules for OpenVLA-OFT.}
\label{tab:impl:oft}
\footnotesize
\begin{tabular*}{\columnwidth}{@{\extracolsep{\fill}}lp{2.6cm}r}
\toprule
Component & Composition & Count \\
\midrule
LLM (Llama-2) & 32 layers $\times$ 7 projections (q, k, v, o, gate, up, down) & 224 \\
Vision featurizer & attention qkv and proj, MLP fc1 and fc2, attention pool & 209 \\
Projector & projector linears & 3 \\
\midrule
Total & & 436 \\
\bottomrule
\end{tabular*}
\end{table}

\begin{table}[h]
\centering
\caption{LoRA target modules for $\pi_{0.5}$.}
\label{tab:impl:pi05}
\footnotesize
\begin{tabular*}{\columnwidth}{@{\extracolsep{\fill}}p{2.9cm}p{3.2cm}r}
\toprule
Component & Composition & Count \\
\midrule
Attention and MLP projections & q/k/v $63{\times}3$, o 36, gate/up/down 108, fc1/fc2 54, out\_proj 27, lm head 1 & 415 \\
adaRMS modulation layers & input LN 18, post-attention LN 18, final norm 1 & 37 \\
Multi-modal projector & & 2 \\
Policy projections & action in/out, time-MLP in/out & 4 \\
\midrule
Total & & 458 \\
\bottomrule
\end{tabular*}
\end{table}

\begin{table}[h]
\centering
\caption{LoRA target modules for X-VLA.}
\label{tab:impl:xvla}
\footnotesize
\begin{tabular*}{\columnwidth}{@{\extracolsep{\fill}}lp{2.6cm}r}
\toprule
Component & Composition & Count \\
\midrule
Action transformer & 24 blocks $\times$ 4 modules (qkv, proj, fc1, fc2) & 96 \\
Vision tower & 12 layers $\times$ 8 modules & 96 \\
Language model & 12 layers $\times$ 6 modules & 72 \\
Projectors & VLM and auxiliary projectors & 2 \\
MTS embeddings & action encoder and decoder fc and bias, soft-prompt hub & 5 \\
\midrule
Total & & 271 \\
\bottomrule
\end{tabular*}
\end{table}

\textbf{Hypernetwork cost.} \cref{tab:impl:hypernet} reports the parameter count and single-pass inference time of the hypernetwork for each backbone. All three hypernetworks share the frozen DINOv3 ViT-L/16 (303M) semantic branch, which is not included in the parameter counts. Generating the condition-specific LoRA weights takes 17--26\,ms.

\begin{table}[h]
\centering
\caption{Hypernetwork size and single-pass inference cost per backbone, measured on a single A40 GPU with bf16 precision and a batch size of one condition.}
\label{tab:impl:hypernet}
\footnotesize
\setlength{\tabcolsep}{3pt}
\begin{tabular*}{\columnwidth}{@{\extracolsep{\fill}}lccc}
\toprule
Backbone & Params (M) & Target modules & Time (ms) \\
\midrule
OpenVLA-OFT & 325.5 & 436 & 26 \\
$\pi_{0.5}$ & 704 & 458 & 23 \\
X-VLA & 196.6 & 271 & 17 \\
\bottomrule
\end{tabular*}
\end{table}

\textbf{Deployment protocol.} The adapter is regenerated at the start of every evaluation episode. The current frame and the relative camera extrinsics are mapped to LoRA factors in a single forward pass, and the result remains fixed while the episode executes. During training, $k{=}8$ frames are sampled from the domain's episodes, and the eight predicted factor sets are averaged into the domain-level factors. The network maps a single frame to weight updates, so deployment uses a single frame directly. The visual evidence is constructed only from the base camera (i.e., the LIBERO agent view or the RoboTwin head camera, following each platform's camera setup). Wrist cameras are part of the policy input but are not used to construct the visual evidence.

\textbf{Number of sampled frames.} During training, $k$ frames are sampled from the domain's episodes and their predicted factor sets are averaged into the domain-level factors, while deployment uses a single frame, so varying $k$ isolates the effect of the training-time averaging. \cref{tab:impl:frames} evaluates \method{} ($\pi_{0.5}$) with $k \in \{1, 4, 8, 16, 32\}$ on \bench. The default $k{=}8$ performs best on every severity level. The choice of $k$ has little effect in-domain, where all settings stay within one point on $L1$ and $L2$, but matters out of domain. With $k{=}1$, the $L3$ success rate is 1.8 points lower than the default. Larger frame counts reduce performance as well, giving 90.7 and 91.1 on $L3$ at $k{=}16$ and $k{=}32$.

\begin{table}[h]
\centering
\caption{Ablation on the number of sampled frames $k$ during training (success rate \%). Evaluated on \bench. Best per column in bold.}
\label{tab:impl:frames}
\footnotesize
\setlength{\tabcolsep}{2.5pt}
\begin{tabular*}{\columnwidth}{@{\extracolsep{\fill}}lccc}
\toprule
$k$ & $L1$ & $L2$ & $L3$ \\
\midrule
$k{=}1$ & 97.6 & 97.9 & 89.8 \\
$k{=}4$ & 98.1 & 97.4 & 90.9 \\
$k{=}8$ & \best{98.5} & \best{98.3} & \best{91.6} \\
$k{=}16$ & 98.0 & 98.2 & 90.7 \\
$k{=}32$ & 98.2 & 97.6 & 91.1 \\
\bottomrule
\end{tabular*}
\end{table}


\section{Real-world setup}
\label{suppl:real}

\begin{figure}[t]
\centering
\includegraphics[width=\columnwidth]{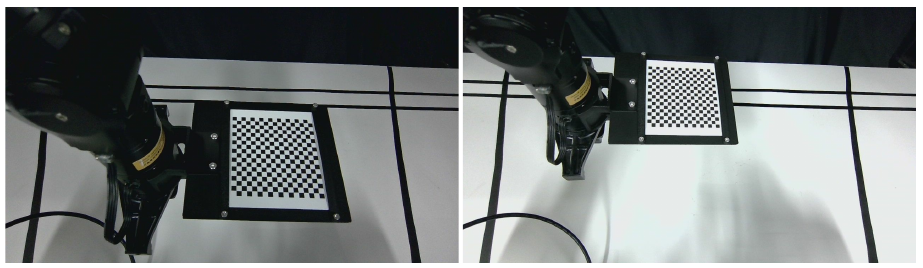}
\caption{Images collected during the eye-to-hand calibration of the base camera.}
\label{fig:real:calibration}
\end{figure}

\textbf{Basic configuration.} The platform is the AgileX COBOT Magic with two six-joint Piper arms, each with a gripper. Observations are captured by one external Orbbec Gemini 335 camera and two wrist-mounted Intel RealSense D405 cameras, all of which stream $640\times480$ RGB at 30\,FPS with depth disabled. The policy input consists of the three RGB streams, a 14-dimensional proprioceptive state covering 12 joint positions and two gripper states, and the language instruction. The policy outputs 14-dimensional actions, with six joint targets and one gripper command per arm. The relative extrinsics of the base camera (the external Orbbec camera) used for the visual evidence are obtained through eye-to-hand calibration with a checkerboard attached to the left-arm end effector, performed separately for each of the three camera poses, and \cref{tab:real:extrinsics} lists the three calibrated extrinsics. \cref{fig:real:calibration} shows images collected during the calibration.

\begin{table}[h]
\centering
\caption{Extrinsics of the base camera for the three camera poses, given as the position (in meters) and orientation (unit quaternion, $q_w$ first) of the camera optical frame in the left arm base frame.}
\label{tab:real:extrinsics}
\footnotesize
\begin{tabular*}{\columnwidth}{@{\extracolsep{\fill}}lccc}
\toprule
 & Pose 1 & Pose 2 & Pose 3 \\
\midrule
$x$ (m) & $-0.007136$ & $+0.005055$ & $+0.003780$ \\
$y$ (m) & $-0.295246$ & $-0.291880$ & $-0.289496$ \\
$z$ (m) & $+0.249447$ & $+0.263490$ & $+0.244589$ \\
$q_w$ & $+0.258252$ & $+0.352651$ & $+0.269531$ \\
$q_x$ & $-0.655131$ & $-0.608473$ & $-0.647807$ \\
$q_y$ & $+0.654434$ & $+0.605813$ & $+0.650794$ \\
$q_z$ & $-0.275365$ & $-0.372005$ & $-0.290114$ \\
\bottomrule
\end{tabular*}
\end{table}

\textbf{Training details.} Training uses four scenes built from three visual factors, namely lighting, the base camera pose, and the tabletop background. The base scene keeps all factors at their defaults, and each of the other three scenes changes exactly one factor. The clean base scene serves as the $L1$ severity level, the single-factor scenes as the $L2$ conditions, and stronger per-factor settings are reserved as $L3$ evaluation conditions. The $L2$ settings are an extra white light, a second camera pose, and a striped tablecloth, and the $L3$ settings are colored stage lighting, a third camera pose, and a checkered tablecloth. We collect 30 demonstrations per scene and task by teleoperation, giving 120 demonstrations per task and 240 in total, or 275,920 timesteps after trimming idle frames. The task instructions are ``Put the carrot on the plate.'' and ``Put the peg into the hole in the board.''
At the backbone interface, each image is resized to $224\times168$ with the aspect ratio preserved and padded to $224\times224$. The 14-dimensional state and action are padded to 32 dimensions. The action horizon is 50. The real-world $\pi_{0.5}^{\dagger}$ baseline is trained with the same configuration and the same 30,000-step budget as in simulation.

\textbf{Inference details.} At deployment, the adapter is regenerated at the start of every episode from the current base-camera frame and the calibrated extrinsics of the active camera pose, following the deployment protocol in \cref{suppl:impl}. \method{} ($\pi_{0.5}$) and the $\pi_{0.5}^{\dagger}$ baseline are evaluated on the four training scenes, which form the in-domain set, and on seven scenes that are unobserved during training. An out-of-domain scene sets one, two, or all three factors beyond their training settings, giving the three single-factor $L3$ scenes (\mbox{1-Axis}), their three pairwise combinations (\mbox{2-Axis}), and the single scene that changes all three factors (\mbox{3-Axis}). The latter four are the compound scenes. Each model is evaluated for 20, 30, 30, and 10 trials per task on the in-domain, \mbox{1-Axis}, \mbox{2-Axis}, and \mbox{3-Axis} scenes, respectively.

\begin{figure}[t]
\centering
\includegraphics[width=\columnwidth]{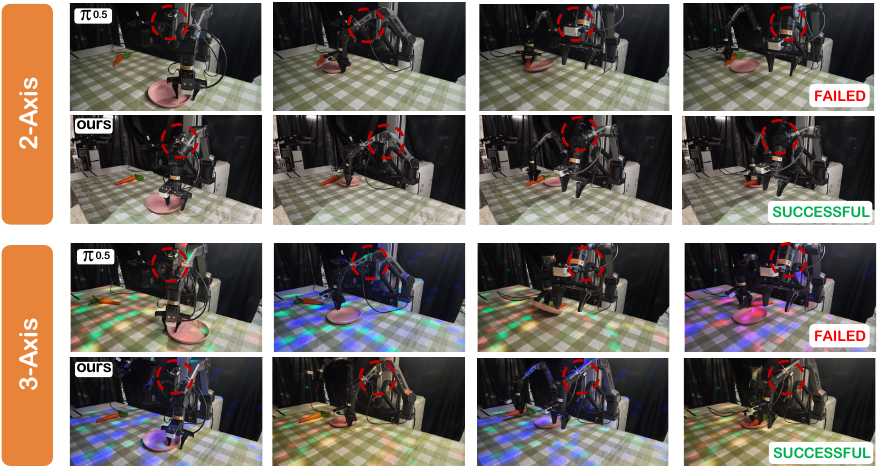}
\caption{\textbf{Comparison of task progress on Carrot on Plate under out-of-domain scenes}. The top half shows a 2-Axis scene that changes the camera pose and the tabletop background, and the bottom half shows the 3-Axis scene. In each half, the top row is the $\pi_{0.5}^{\dagger}$ baseline and the bottom row is \method{} ($\pi_{0.5}$). The baseline fails in both conditions while \method{} succeeds.}
\label{fig:real:compare1}
\end{figure}

\begin{figure}[t]
\centering
\includegraphics[width=\columnwidth]{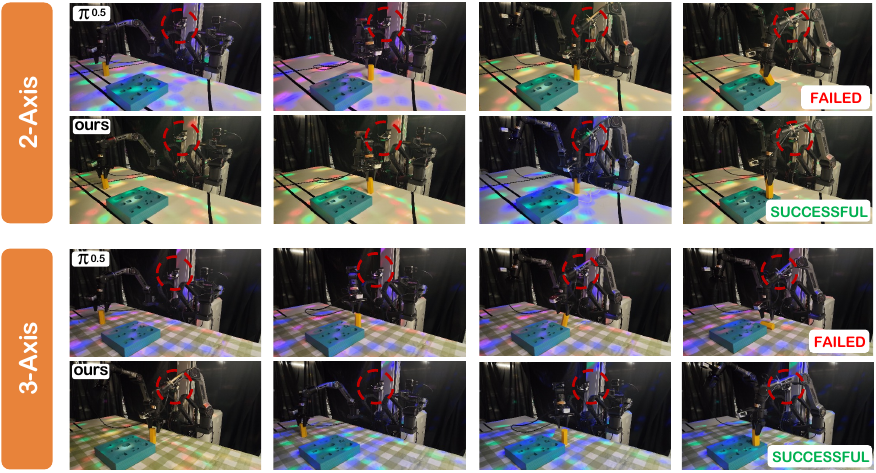}
\caption{\textbf{Comparison of task progress on Peg Insertion under out-of-domain scenes}. The top half shows a 2-Axis scene that changes the camera pose and lighting, and the bottom half shows the 3-Axis scene. In each half, the top row is the $\pi_{0.5}^{\dagger}$ baseline and the bottom row is \method{} ($\pi_{0.5}$). The baseline fails in both conditions while \method{} completes the insertion.}
\label{fig:real:compare2}
\end{figure}

\begin{figure*}[t]
\centering
\includegraphics[width=\textwidth]{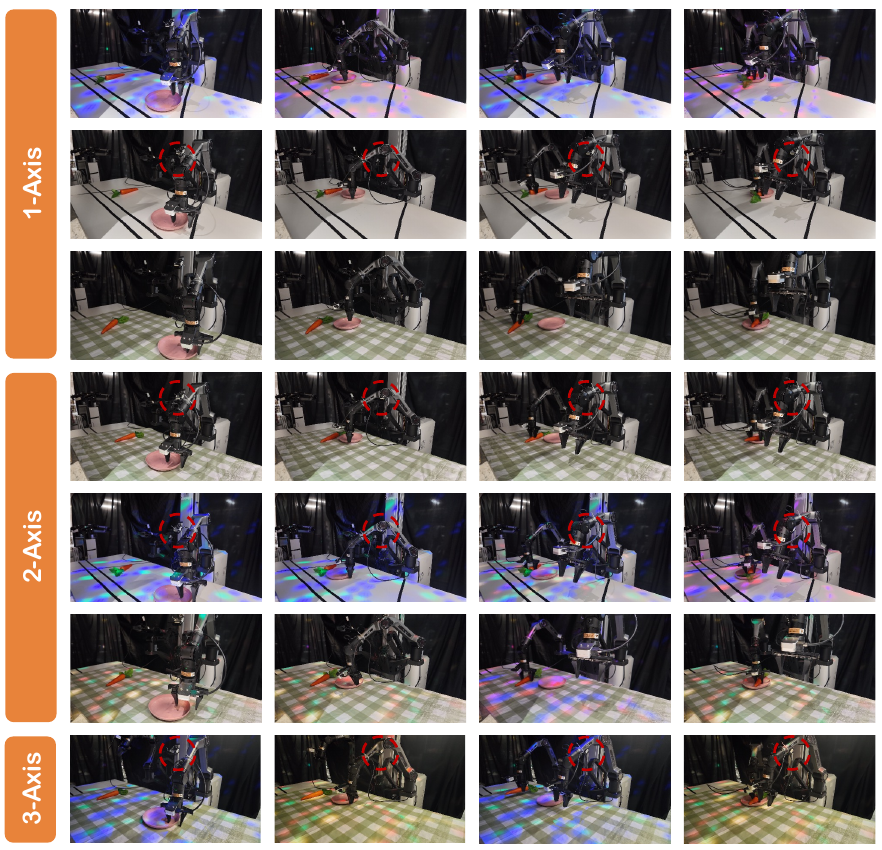}
\caption{\textbf{Qualitative results of \method{} ($\pi_{0.5}$) on Carrot on Plate under the seven out-of-domain real-world scenes}. Each row shows four chronological frames of one trial, in which the arm moves from its initial pose above the plate to the carrot, grasps it, and places it on the plate. Rows 1--3 (1-Axis, $L3$) change the lighting, the base camera pose, and the tabletop background, respectively. Rows 4--6 (2-Axis) change the camera pose and the background, the lighting and the camera pose, and the lighting and the background, respectively. Row 7 (3-Axis) changes all three factors. The frames are captured by a third-person camera, and red dashed circles mark the displaced base camera.}
\label{fig:real:carrot}
\end{figure*}

\begin{figure*}[t]
\centering
\includegraphics[width=\textwidth]{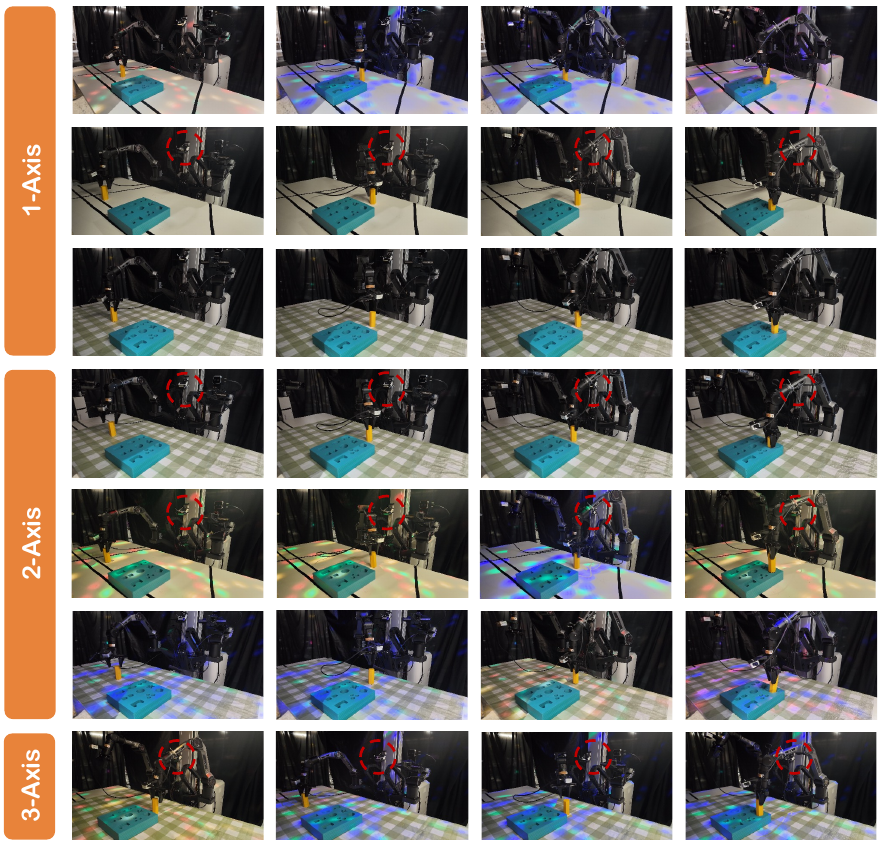}
\caption{\textbf{Qualitative results of \method{} ($\pi_{0.5}$) on Peg Insertion under the seven out-of-domain real-world scenes}, with rows arranged as in \cref{fig:real:carrot}. The arm reaches the standing peg, grasps and lifts it, and lowers it into a hole of the board.}
\label{fig:real:peg}
\end{figure*}

\textbf{Qualitative results.} \cref{fig:real:carrot,fig:real:peg} show successful trials of \method{} ($\pi_{0.5}$) on all seven out-of-domain scenes. Each successful trial follows the same general stages, in which the arm reaches the object, grasps and lifts it, and delivers it to the target. Peg Insertion is the harder task for both models, with \method{} ($\pi_{0.5}$) succeeding in 20--30\% of its out-of-domain trials. \cref{fig:real:compare1,fig:real:compare2} contrast the task progress of the $\pi_{0.5}^{\dagger}$ baseline and \method{} ($\pi_{0.5}$) on Carrot on Plate and Peg Insertion under 2-Axis and 3-Axis scenes. In all four illustrated comparisons, the baseline fails while \method{} completes the task.


\section{Adapter module sensitivity analysis}
\label{suppl:modules}

This section details the sensitivity ranking used in the module-coverage ablation. We rank all 458 target modules of the $\pi_{0.5}$ backbone by a sensitivity score, defined as the squared Frobenius norm of the learned update $\lVert B_m A_m \rVert_F^2$. \cref{tab:impl:sensitivity} groups the modules into the VLM (the vision tower and the dense language model) and the action expert, and reports the share of each group in the summed squared update norms. The VLM MLPs account for 66.3\% of the total, followed by the VLM attention (20.4\%), the expert MLPs (5.8\%), the remaining VLM modules (4.6\%), the expert attention (1.8\%), and the expert adaRMS modulation layers (1.1\%). The adaRMS group comprises the 37 modulation layers inside the RMS norms of the action expert, each a linear layer that maps a 1024-dimensional conditioning vector to $3{\times}1024$ per-channel scale, shift, and gate factors, on which the LoRA factors are applied. Low-sensitivity modules are largely confined to the final projection layers, and the final attention layers yield near-zero updates after training. Highly sensitive modules cluster within the feed-forward gates of the intermediate language layers (12--16) and the vision-encoder MLPs.

\begin{table}[h]
\centering
\caption{Sensitivity of the $\pi_{0.5}$ adapter by component group. Each value is the group's share of the summed squared update norms.}
\label{tab:impl:sensitivity}
\footnotesize
\begin{tabular*}{\columnwidth}{@{\extracolsep{\fill}}lr}
\toprule
Component group & Share (\%) \\
\midrule
VLM MLP & 66.3 \\
VLM attention & 20.4 \\
Expert MLP & 5.8 \\
VLM remaining modules & 4.6 \\
Expert attention & 1.8 \\
Expert adaRMS modulation layers & 1.1 \\
\bottomrule
\end{tabular*}
\end{table}


\end{document}